\documentclass[10pt,a4paper]{article}
\usepackage[T1]{fontenc}
\usepackage[utf8]{inputenc}
\usepackage{lmodern}
\usepackage{microtype}
\usepackage{amsmath,amssymb,mathtools}
\usepackage{graphicx}
\usepackage{booktabs}
\usepackage{tabularx}
\usepackage{array}
\usepackage{geometry}
\usepackage[hidelinks]{hyperref}
\title{Backpropagation-Free Local Unsupervised Learning on Recurrent Neural Circuits}
\author{Taisuke Katayose}
\date{}

\begin{document}
\maketitle
\begin{abstract}
Modern deep learning relies on multi-layer backpropagation, sequence-length activation buffers, global normalization (Softmax or partition functions), and often modality-specific network architectures. We propose a modality-agnostic, general-purpose local unsupervised learning architecture that operates on arbitrary bidirectional and cyclic neural graphs using strictly 1-hop local updates---without backpropagation, global Softmax or model-sampling phases, external labels, or sequence-length history storage. Part I (Sections 1--4) develops a distribution-agnostic general theory uniting four elements: (1) circuit-wide normalized probability density estimation, (2) a causal probabilistic model with finite transmission delay (1-step lag) that automatically preserves unit global normalization $Z(\theta) \equiv 1$ on arbitrary cyclic graphs, (3) 1-hop local decomposition via variational free energy, and (4) unified local gradient descent over both neural states and synaptic parameters with timescale separation. Part II (Sections 5--8) applies this framework to a minimal worked example using binary Bernoulli and continuous Gaussian distributions, deriving a sampling-free local quadratic upper bound and explicit per-step update equations (fast local relaxation, prediction-error Hebbian plasticity, and automatic variance-weighted $L_2$ weight decay), along with a term-by-term comparison with conventional machine learning, a constant-$O(1)$-memory online (stream-by-stream) learning algorithm, a self-contained minimal reference implementation with visual verification of online learning, prediction, and autonomous generation, and its direct suitability for physically parallel neuromorphic hardware.
\end{abstract}


\begin{center}\large\textbf{Part I: General Theory (Density Estimation, Causal Normalization, and Local Variational Decomposition)}\end{center}

\section{Introduction}

\subsection{Advances in Deep Learning and Three Non-Local Bottlenecks}

Over the past four decades, successive architectural and algorithmic breakthroughs in artificial neural networks have transformed image recognition, speech processing, natural language understanding, and reinforcement learning. Following the popularization of error backpropagation (Rumelhart et al., 1986), multilayer perceptrons (MLPs) and convolutional neural networks (CNNs) demonstrated that hierarchical representations can be learned directly from raw data without hand-engineered features. For sequential data with temporal structure, recurrent neural networks (RNNs) introduced backpropagation through time (BPTT), unrolling cyclic graphs across time to propagate gradients backward, while Transformers (Vaswani et al., 2017) replaced recurrence with global self-attention to process all past tokens in parallel at scale. In unsupervised generative modeling without external labels, two major paradigms have matured: directed latent-variable models such as variational autoencoders (VAEs; Kingma \& Welling, 2014), which maximize the evidence lower bound (ELBO) over layered architectures via backpropagation, and undirected energy-based models such as Boltzmann machines (Ackley et al., 1985), which allow arbitrary symmetric recurrence at the cost of an intractable global normalizing constant.

While these architectures excel on parallel GPU clusters and will remain central to applied artificial intelligence, both computational neuroscience---seeking to understand the operating principles of biological brains---and machine learning theory aimed at decentralized, low-power neuromorphic hardware have repeatedly highlighted three \emph{non-local} computational bottlenecks in standard deep learning (Crick, 1989; Lillicrap et al., 2020):

\begin{itemize}
\item \textbf{Spatial non-locality (multi-layer backpropagation and weight transport):} Updating a synaptic weight deep inside a standard neural network requires propagating output-layer error gradients backward through many downstream weight matrices---specifically the exact transposes of the forward weights---and waiting until the full forward pass completes before backward updates can begin (\emph{backward locking}). A physical synapse, however, is a microscopic junction connecting only a presynaptic neuron and a postsynaptic neuron; it has no physical wiring to read distant weights, activities, or error signals multiple hops away.
\item \textbf{Temporal non-locality (sequence-length activation storage):} Training an RNN with BPTT requires storing intermediate hidden-state vectors for every time step so that future losses can send gradients back to past weights, incurring memory cost $O(T)$ in sequence length $T$. Similarly, Transformers retain key--value caches over all previous tokens to compute global attention weights. Biological neural circuits possess no mechanism to rewind and replay a tape of past activations; they must learn continuously and online---updating step by step as sensory streams arrive.
\item \textbf{Normalization non-locality (layer-wide and state-space global sums):} For a probabilistic model to learn meaningful data structure, raising the probability of observed inputs must automatically lower the probability of unobserved regions, which requires maintaining unit total probability mass (normalization). Standard classifiers and autoregressive language models achieve this through Softmax over the entire output layer or vocabulary, whereas undirected Boltzmann machines require dividing by a global partition function over all network configurations, necessitating non-local \emph{negative-phase} sampling from the model itself.
\end{itemize}

Throughout this paper, we use the term \emph{local} to mean that every neuron and every synapse updates using only variables belonging to its directly connected physical neighbors---without multi-layer backpropagation, without sequence-length activation storage, and without global layer-wide or state-space normalization---while the aggregate effect of these local updates still minimizes a coherent global statistical objective.

\subsection{Design Desiderata for a Biologically Plausible Local Learning Architecture}

Guided by the physical and biological constraints under which real neural tissue operates, and aiming for a general-purpose learning mechanism not tied to a specific task or data modality, we seek an architecture that simultaneously satisfies six properties:

\begin{enumerate}
\item \textbf{Unsupervised learning:} Natural environments rarely provide curated human labels. The foundation of learning should therefore autonomously extract statistical structure and useful internal representations directly from unlabeled sensory streams.
\item \textbf{Physical locality:} Because a biological synapse is a local chemical or electrical contact between two neurons, all neural state updates and synaptic plasticity rules must depend solely on variables available at directly connected neighbors.
\item \textbf{Arbitrary recurrent connectivity:} Cortical anatomy is not a strictly layered feedforward graph; it abounds in bidirectional inter-area projections, lateral connections, and multi-step recurrent loops with no guarantee of symmetric forward and backward weights. The learning rule should operate natively on arbitrary directed, asymmetric, cyclic graphs.
\item \textbf{Uniform local rule and emergent specialization:} Conventional machine learning typically hand-designs specialized modules (encoders, decoders, attention blocks, convolutional layers) and separate training procedures for different parts of a network. Rather than assigning bespoke rules or pre-specified roles to individual neurons, a uniform local update rule across the circuit should allow each neuron to self-organize into distinct feature representations according to its connectivity and the statistics of its inputs.
\item \textbf{Modality generality:} Across mammalian neocortex, regions processing vision, audition, and somatosensation share many common features in their local microcircuitry and exhibit cross-modal plasticity when sensory inputs are rerouted during development. This points to a common learning principle independent of modality-specific inductive biases such as image convolutions or token attention.
\item \textbf{Temporal causality and constant memory:} Signal propagation along axons and across synapses incurs a finite physical delay, making instantaneous mutual interaction between distant neurons impossible. Moreover, online operation requires constant $O(1)$ temporal state memory rather than buffers that grow with sequence length.
\end{enumerate}

Building on an earlier probability-density formulation (Katayose, 2023), this paper presents a theory and minimal online implementation satisfying these six properties in two parts. Part I (Sections 2--4) compares major existing architectures (Section 2) and develops the distribution-agnostic general theory (Sections 3--4). Part II (Sections 5--8) applies this theory to a concrete example---binary Bernoulli cortical neurons with a continuous Gaussian sensory layer---deriving the local update equations (Sections 5--6), mapping them to conventional ML alongside a minimal constant-memory online implementation (Section 7), and discussing limitations and future work (Section 8). A complete notation table and glossary are provided in Appendix B.

\section{Related Work and Architectural Comparison}

We contrast major architectures in machine learning and computational neuroscience with the proposed framework to clarify which of the six desiderata in Section 1.2 each approach satisfies and where structural gaps remain. Table 1 summarizes the comparison.

\begin{table}[htbp]
\centering
\footnotesize
\setlength{\tabcolsep}{2.5pt}
\caption{Comparison of major architectures against the six desiderata of Section 1.2 (comparing structural properties by design rather than predictive accuracy). $\checkmark$: satisfied natively; Partial: partially satisfied or under extra constraints; --: not satisfied. Columns: (1) Unsupervised, (2) Locality, (3) Arbitrary cyclic, (4) Uniform rule, (5) Modality generality, (6) Temporal causality.}
\begin{tabularx}{\linewidth}{>{\raggedright\arraybackslash}p{3.2cm}cccccc>{\raggedright\arraybackslash}X}
\toprule
Architecture / Method & (1) & (2) & (3) & (4) & (5) & (6) & Primary Constraint / Approximation \\
\midrule
MLP / CNN (Backprop) & Partial & -- & -- & -- & Partial & -- & Directed layered graph; requires multi-layer BP and global Softmax \\
RNN (BPTT) & $\checkmark$ & -- & Partial & -- & $\checkmark$ & -- & Unrolls recurrence in time; requires $O(T)$ history backpropagation \\
Transformer & $\checkmark$ & -- & -- & -- & $\checkmark$ & -- & Global attention over all past tokens, KV cache, Softmax, and BP \\
VAE (Kingma \& Welling, 2014) & $\checkmark$ & -- & -- & Partial & $\checkmark$ & Partial & Layered encoder/decoder requiring multi-layer BP \\
Boltzmann Machine (Ackley et al., 1985) & $\checkmark$ & Partial & $\checkmark$ & $\checkmark$ & $\checkmark$ & -- & Simultaneous undirected loops require global $Z$ and negative-phase sampling \\
Predictive Coding (Rao \& Ballard, 1999) & $\checkmark$ & $\checkmark$ & Partial & $\checkmark$ & $\checkmark$ & Partial & Primarily formulated for hierarchical continuous Gaussian networks \\
Equilibrium Prop. (Scellier \& Bengio, 2017) & Partial & $\checkmark$ & Partial & Partial & $\checkmark$ & -- & Requires symmetric weights and two-phase equilibrium contrast \\
Forward-Forward (Hinton, 2022) & Partial & $\checkmark$ & Partial & -- & $\checkmark$ & Partial & Contrastive positive/negative goodness rather than normalized density \\
\textbf{Proposed Architecture} & $\checkmark$ & $\checkmark$ & $\checkmark$ & $\checkmark$ & $\checkmark$ & $\checkmark$ & Incurs mean-field and online causal filtering approximations (Secs. 4.2, 6.3) \\
\bottomrule
\end{tabularx}
\end{table}

\subsection{Maximum Likelihood, Autoregressive Models, and VAEs}

Minimizing the negative log-likelihood of observed data under a normalized probability model is the cornerstone of statistical unsupervised learning, asymptotically minimizing the KL divergence from the true data distribution to the model distribution. Autoregressive sequence models---including large language models---factorize joint sequence probabilities into products of past-to-present conditionals, maintaining exact unit normalization without a global partition function. This idea of achieving unit normalization via temporal causal factorization is deeply shared with our framework.

Two crucial differences separate standard autoregressive models and VAEs from our approach. First, autoregressive models condition directly on observed tokens, requiring a vocabulary-wide Softmax normalization at every step and multi-layer backpropagation for internal representation learning. Second, while VAEs (Kingma \& Welling, 2014) share both unobserved latent variables and the variational free energy (negative ELBO) objective, they restrict the generative model to a directed layered decoder, perform inference via a separate feedforward encoder (amortized variational inference) trained with multi-layer backpropagation, and rely on sampling-based discrete gradient estimators (such as REINFORCE or Gumbel-Softmax) when latents are discrete. By applying temporal causal factorization directly to an internal arbitrary recurrent graph, our framework achieves single-neuron normalization and local iterative inference without Softmax, a separate encoder, or multi-layer backpropagation.

\subsection{Sequence Models: BPTT-Trained RNNs and Transformers}

Standard sequence modeling in machine learning relies on BPTT-trained RNNs and self-attention Transformers (Vaswani et al., 2017), both of which sacrifice temporal locality to capture long-range dependencies. BPTT treats a recurrent graph over steps $1 \dots T$ as a deep directed acyclic graph (DAG) unrolled in time, retaining all intermediate hidden states to propagate terminal gradients backward with $O(T)$ memory cost. Real-time recurrent learning (RTRL; Williams \& Zipser, 1989) avoids backward unrolling and runs online, but must maintain non-local sensitivity matrices across the network at $O(N^4)$ computational cost. Transformers remove recurrent hidden states altogether, storing key--value caches of all past tokens so that inference memory and attention cost grow with context length.

Although the proposed circuit resembles an RNN in updating a hidden state at every step, its learning and memory mechanisms are fundamentally different. Updating any synaptic weight requires only the current local prediction error and the immediately preceding firing probability; no activation history is saved for backward passes. Short-term context is sustained online by recurrent cortical activity patterns, while long-term statistical structure is consolidated into slow synaptic weights, keeping temporal state memory strictly constant at $O(1)$ regardless of sequence length.

\subsection{Energy-Based Models and Boltzmann Machines}

Among classical neural models, the Boltzmann machine (Ackley et al., 1985) is conceptually closest to our framework: both feature arbitrary bidirectional recurrent connectivity, binary neurons, local Hebbian correlation statistics, and a unified energy-based description. However, Boltzmann machines define interactions as \emph{simultaneous} undirected couplings, causing cyclic loops to break unit normalization. Restoring unit mass requires dividing by a global partition function $Z(\theta)$ over all $2^N$ network states, whose log-gradient introduces a non-local \emph{negative phase} requiring model sampling (e.g., Contrastive Divergence, Hinton, 2002; or wake--sleep, Hinton et al., 1995).

Our starting point is the physical fact that synaptic transmission takes finite time, so instantaneous simultaneous mutual couplings do not exist in biological circuits. Conditioning each neuron on the previous time step preserves every bidirectional, asymmetric, and multi-hop recurrent pathway across time while eliminating simultaneous loops completely, yielding $Z(\theta) \equiv 1$ and removing negative-phase sampling.

\subsection{Free Energy Principle, Predictive Coding, and Modern Local Learning Rules}

In theoretical neuroscience, the free energy principle (Friston, 2010) proposes that biological agents unify perception (inference) and learning by minimizing variational free energy. Sharing this variational foundation, our contribution provides a general framework on arbitrary cyclic graphs without a global normalizing constant, and---in the concrete binary example of Part II---derives explicit sampling-free update rules via a local quadratic upper bound (Jaakkola \& Jordan, 1997).

Predictive coding (Rao \& Ballard, 1999; Whittington \& Bogacz, 2017; Millidge et al., 2021) shares the dynamical motif of fast error-driven activity relaxation coupled with slow local synaptic plasticity, but has predominantly been formulated for hierarchical continuous Gaussian networks. Equilibrium Propagation (Scellier \& Bengio, 2017) uses continuous-time local relaxation on an energy function but requires symmetric weights and a two-phase contrast between free and nudged equilibria. The Forward-Forward algorithm (Hinton, 2022) eliminates multi-layer backpropagation via layer-wise local objectives, but relies on contrasting positive and negative data goodness rather than normalized density estimation. Similarly, e-prop (Bellec et al., 2020) achieves efficient online learning in recurrent spiking networks by combining local eligibility traces with top-down error signals broadcast from a task loss, whereas our framework performs label-free normalized probability density estimation without external task errors. Our architecture operates on arbitrary asymmetric cyclic weights as a single-phase continuous gradient flow without negative data synthesis or two-phase contrasts.

\section{General Theory: Architectural Overview, Normalized Density Estimation, and Temporal Causality}

In this section and Section 4, we develop the general theory prior to assuming any specific neural distribution family (such as Bernoulli or Gaussian). Before introducing equations, Figure 1 and Table 2 make transparent what architecture the theory assumes, how every variable and parameter corresponds to conventional machine learning, and how information flows across the circuit.

\begin{figure}[htbp]
\centering
\includegraphics[width=\linewidth]{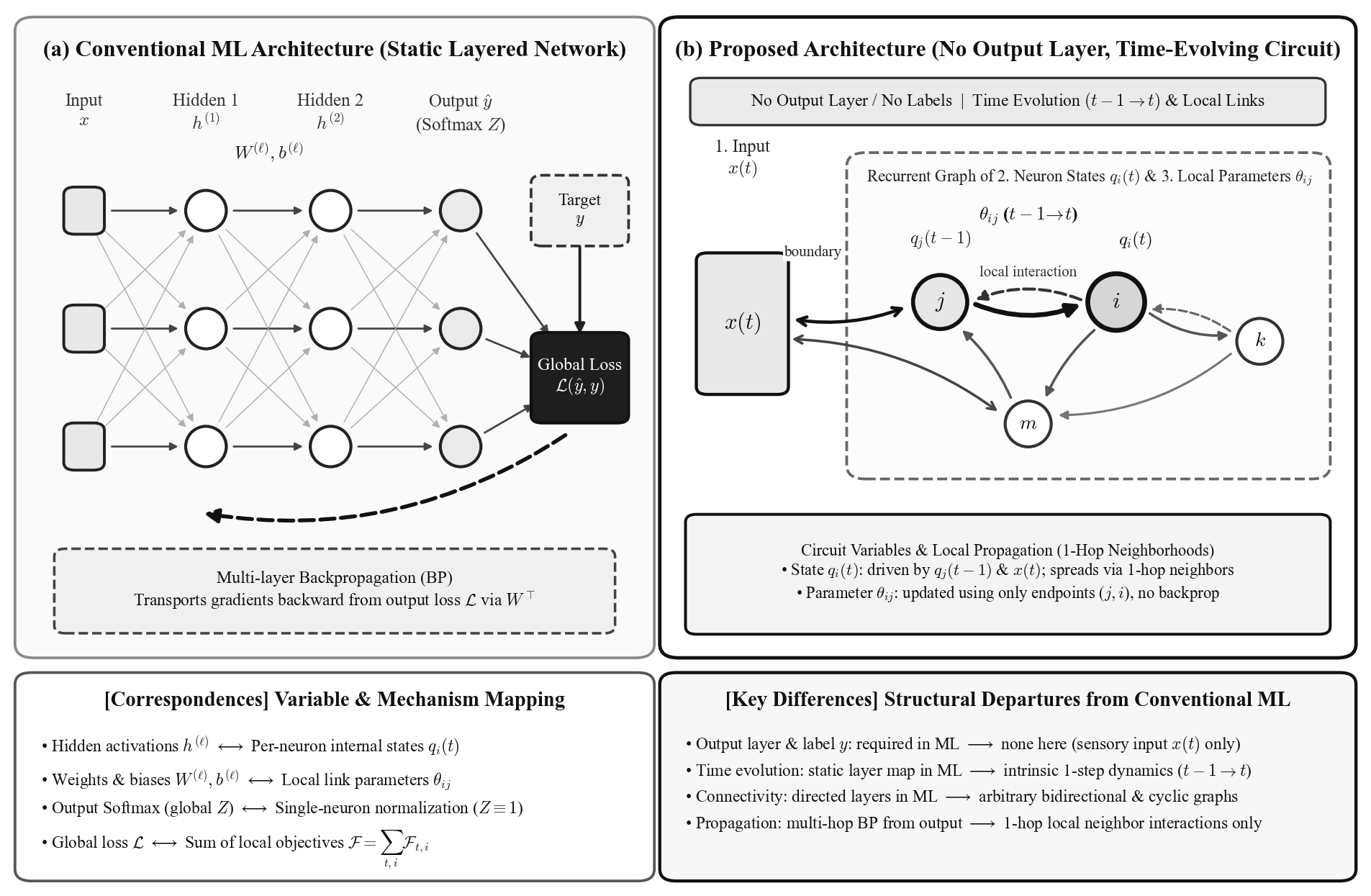}
\caption{Conventional ML architecture versus the proposed general architecture (top) with explicit correspondences and key differences (bottom). (a) Conventional ML (static layered network): input $x$ propagates unidirectionally through hidden layers $h^{(1)}, h^{(2)}$ to output $\hat{y}$ (Softmax $Z$), where a global loss $\mathcal{L}(\hat{y}, y)$ against external target $y$ drives multi-layer backpropagation (BP). (b) Proposed general architecture (no output layer, time-evolving circuit): without an output layer or labels, the circuit consists of three variable types---1. external input $x(t)$, 2. internal neuron states $q_i(t)$, and 3. local link parameters $\theta_{ij}$---evolving in time ($t-1 \to t$) and propagating changes strictly through 1-hop neighbor interactions.}
\end{figure}

\textbf{Variables and correspondence with conventional ML.} Before deriving the objective function and update equations, Figure 1(b) clarifies what variables exist in the circuit and how they map onto familiar machine learning concepts. Only three variable types are involved:

\begin{itemize}
\item \textbf{1. External sensory input $x(t)$:} Sensory observations arriving from the environment at each time step $t$ and interacting directly with boundary neurons. Unlike supervised networks, there is no output layer $\hat{y}$ and no external label $y$.
\item \textbf{2. Internal neuron states $q_i(t)$ (analogous to hidden activations $h^{(\ell)}$):} The activity state (probability distribution over the unobserved stochastic internal state $v_i(t)$) of each neuron $i$ on an arbitrary cyclic graph at step $t$. Across time steps, signals travel from directly connected previous states $q_j(t-1)$ via links $\theta_{ij}$ (time evolution $t-1 \to t$), and changes triggered by $x(t)$ spread across the circuit strictly through 1-hop interactions between directly connected neighbors.
\item \textbf{3. Local link parameters $\theta_{ij}$ (analogous to weights and biases $W^{(\ell)}, b^{(\ell)}$):} The connection parameters on the direct link from neuron $j$ to neuron $i$. Rather than receiving multi-layer error signals from a distant output layer, each link $\theta_{ij}$ updates using only local information at its two endpoint neurons ($j$ and $i$).
\end{itemize}

Table 2 summarizes the Part I notation and its direct ML counterparts (writing $q_{t,i}$ for $q_i(t)$ and $\theta_i$ for the local parameters incoming to neuron $i$). Sections 3.1--4.3 then derive the update laws step by step in the natural sequence: probability density estimation $\to$ local objective construction $\to$ gradient descent applied uniformly to all variables.

\begin{table}[htbp]
\centering
\footnotesize
\setlength{\tabcolsep}{4.5pt}
\caption{Notation in Part I (General Theory) and direct correspondence with conventional machine learning.}
\begin{tabularx}{\linewidth}{>{\raggedright\arraybackslash}p{3.4cm}>{\raggedright\arraybackslash}p{3.9cm}>{\raggedright\arraybackslash}X}
\toprule
Symbol & Role in General Theory & Conventional ML Counterpart \\
\midrule
$x(t), \; X=x(1:T)$ & External sensory input at step $t$, and observed sequence & Input vector and sequential input data \\
$v(t) = (v_1(t), \dots, v_N(t))$ & Internal latent state vector of $N$ neurons & Unobserved stochastic latent variables (VAE / BM hidden units) \\
$q_{t,i}, \; q(v)$ & Variational state distribution of neuron $i$ at step $t$ & Hidden-layer activation $h_i^{(\ell)}$ (internal representation) \\
$\theta_i, \; \theta$ & Local parameters attached directly to neuron $i$ & Incoming weights and bias into unit $i$ ($W_{i\cdot}, b_i$) \\
$\mathrm{nb}(i), \; \mathrm{pa}(i)$ & Direct 1-hop neighborhood and presynaptic parent set & Adjacent / fan-in units in a sparse graph \\
$\phi_i(v_i(t) \mid v(t-1), \theta_i)$ & Single-neuron normalized causal transition probability & 1-step state transition + per-unit local normalization \\
$\phi_{\mathrm{obs}}(x(t) \mid v(t), \theta)$ & Normalized observation model generating $x(t)$ from $v(t)$ & Generative decoder mapping latents to input space \\
$\mathcal{F}(q, \theta) = \sum_{t,i} \mathcal{F}_{t,i}$ & Variational free energy decomposed into a 1-hop local sum & Negative ELBO (locally decomposed counterpart of global $\mathcal{L}$) \\
\bottomrule
\end{tabularx}
\end{table}

Sections 3.1--3.3 now establish why unsupervised learning takes the form of normalized density estimation, why simultaneous cyclic loops destroy normalization, and why a one-step transmission delay resolves the problem on arbitrary directed graphs.

\subsection{Unsupervised Learning as Normalized Density Estimation}

Let $X := x(1:T) = (x(1), \dots, x(T))$ denote a stream of external sensory inputs generated by an unknown true distribution $P_{\mathrm{true}}(X)$ (with static single-step data $T=1$ as a special case). Collecting slow synaptic weights and biases into $\theta$, let $p_\theta(X)$ be the non-negative probability density that the circuit assigns to sensory data $X$. The first pillar of the theory is that $p_\theta(X)$ satisfies \emph{probability conservation (normalization)} for all parameter values $\theta$:

\begin{equation}
\int p_\theta(X)\,dX \equiv 1 \qquad \left(\text{or}\;\; \sum_X p_\theta(X) \equiv 1 \;\;\text{for discrete } X\right).
\end{equation}

Why is Eq. (1) indispensable for unsupervised learning? Consider an unnormalized non-negative function $\tilde{p}_\theta(X)$ whose parameters $\theta$ are updated to lower $-\ln \tilde{p}_\theta(X)$ whenever data $X$ is observed. Because the total integral of $\tilde{p}_\theta(X)$ is unconstrained, gradient descent collapses to the trivial solution $\tilde{p}_\theta(X) \to \infty$ uniformly everywhere, learning nothing about the data's statistical structure.

When Eq. (1) is enforced, probability mass obeys a zero-sum conservation law: lowering $-\ln p_\theta(X)$ to raise $p_\theta(X)$ at observed data points automatically pushes down density in unobserved regions so that the total mass remains unity. The expected objective under $P_{\mathrm{true}}(X)$ is the cross-entropy, which differs from the KL divergence only by the $\theta$-independent data entropy $H(P_{\mathrm{true}}) := -\mathbb{E}_{P_{\mathrm{true}}}[\ln P_{\mathrm{true}}(X)]$:

\begin{equation}
\begin{aligned}
  \mathbb{E}_{X \sim P_{\mathrm{true}}}\!\big[-\ln p_\theta(X)\big] &= \mathrm{KL}\!\big(P_{\mathrm{true}} \,\|\, p_\theta\big) + H(P_{\mathrm{true}}), \\
  \mathrm{KL}\!\big(P_{\mathrm{true}} \,\|\, p_\theta\big) &:= \int P_{\mathrm{true}}(X)\ln\frac{P_{\mathrm{true}}(X)}{p_\theta(X)}\,dX \;\ge\; 0.
  \end{aligned}
\end{equation}

Equation (2) shows that minimizing $-\ln p_\theta(X)$ under normalization (1) is equivalent to minimizing $\mathrm{KL}(P_{\mathrm{true}} \,\|\, p_\theta)$ and aligning $p_\theta$ with $P_{\mathrm{true}}$. Crucially, the circuit never needs to compute or output the numerical value of $p_\theta(X)$ explicitly: as long as a normalized density $p_\theta$ is mathematically well-defined and internal variables follow local gradients that decrease $-\ln p_\theta$ (or its variational upper bound in Section 4), the circuit as a whole performs density estimation.

\subsection{Local Decomposition and Normalization Breakdown in Simultaneous Loops}

Next consider a circuit of $N$ internal neurons $i \in \{1, \dots, N\}$ with state variables $v_i$ and 1-hop neighborhoods $\mathrm{nb}(i)$. If the negative log-density decomposes into a sum of local potentials $E_i(\mathrm{nb}(i); \theta_i)$,

\begin{equation}
-\ln p_\theta(v) = \sum_{i=1}^{N} E_i\big(\mathrm{nb}(i); \theta_i\big),
\end{equation}

then the partial derivative with respect to any parameter $\theta_i$ or state $v_i$ depends solely on terms within the direct neighborhood of neuron $i$, enabling local updates without multi-layer backpropagation. Forming the joint density as a product of local conditionals $\phi_i$ naturally yields Eq. (3) via $-\ln \prod_i \phi_i = \sum_i (-\ln \phi_i)$.

While a product of local conditionals automatically sums to $1$ on a directed acyclic graph (DAG), conditioning simultaneous states on one another across a bidirectional or cyclic loop breaks Eq. (1). Consider the simplest symmetric two-neuron loop over binary states $v_1, v_2 \in \{0, 1\}$, where each neuron agrees with its neighbor with probability $p \in (0, 1)$ and disagrees with probability $1-p$: $\phi_1(v_1 = v_2 \mid v_2) = \phi_2(v_2 = v_1 \mid v_1) = p$. Each factor is individually normalized ($\sum_{v_1}\phi_1(v_1 \mid v_2) = 1$, $\sum_{v_2}\phi_2(v_2 \mid v_1) = 1$), yet summing their product over all four joint states $(0,0), (0,1), (1,0), (1,1)$ yields

\begin{equation}
\sum_{v_1, v_2 \in \{0, 1\}} \phi_1(v_1 \mid v_2)\,\phi_2(v_2 \mid v_1) = 2p^2 + 2(1-p)^2 = 1 + (2p - 1)^2 > 1 \qquad (p \neq 1/2).
\end{equation}

Whenever the two neurons are correlated ($p \neq 1/2$), mutual reinforcement pushes the total sum strictly above $1$.

As this example illustrates, forming an unnormalized product $\tilde{p}_\theta(v) := \exp\big(-\sum_i E_i(\mathrm{nb}(i); \theta_i)\big)$ from local potentials $E_i$ (such as $-\ln \phi_i$ above) on a graph with simultaneous loops breaks unit mass. Undirected models such as Boltzmann machines therefore divide by the global partition function $Z(\theta) := \sum_v \tilde{p}_\theta(v)$, setting $p_\theta(v) = \tilde{p}_\theta(v)/Z(\theta)$. Differentiating $-\ln p_\theta(v) = \sum_i E_i(\mathrm{nb}(i); \theta_i) + \ln Z(\theta)$ with respect to $\theta$ gives

\begin{equation}
\begin{aligned}
  \nabla_\theta \ln Z(\theta) &= \frac{1}{Z(\theta)} \sum_{v'} \nabla_\theta \exp\!\left(-\sum_{i=1}^{N} E_i(\mathrm{nb}'(i); \theta_i)\right) \\
  &= -\sum_{v'} \frac{\tilde{p}_\theta(v')}{Z(\theta)} \nabla_\theta \sum_{i=1}^{N} E_i(\mathrm{nb}'(i); \theta_i) \\
  &= -\mathbb{E}_{v' \sim p_\theta}\!\left[\nabla_\theta \sum_{i=1}^{N} E_i(\mathrm{nb}'(i); \theta_i)\right],
  \end{aligned}
\end{equation}

and therefore the negative log-probability gradient splits into a positive phase and a negative phase:

\begin{equation}
\begin{aligned}
  \nabla_\theta \big(-\ln p_\theta(v)\big) &= \underbrace{\nabla_\theta \sum_{i=1}^{N} E_i(\mathrm{nb}(i); \theta_i)}_{\text{positive phase: local}} \\
  &\quad - \underbrace{\mathbb{E}_{v' \sim p_\theta}\!\left[\nabla_\theta \sum_{i=1}^{N} E_i(\mathrm{nb}'(i); \theta_i)\right]}_{\text{negative phase: non-local network-wide expectation}}.
  \end{aligned}
\end{equation}

Although the first term is local to neuron $i$, the second term $\nabla_\theta \ln Z(\theta)$ takes an expectation under $p_\theta(v')$, which couples every synapse across the entire network through $Z(\theta)$---destroying physical locality. Moreover, because the state space grows as $2^N$ for $N$ binary neurons, evaluating $Z(\theta)$ directly is intractable, forcing energy-based models to rely on MCMC negative-phase sampling.

\subsection{General Establishment of $Z(\theta) \equiv 1$ via Temporal Causality}

The dilemma in Eqs. (4)--(5) arises solely from placing interactions at the \emph{same} instant. In physical neural circuits, axonal conduction, neurotransmitter release, and receptor binding all take finite time; hence the state $v_i(t)$ of neuron $i$ at step $t$ cannot depend instantaneously on other neurons at step $t$, but only on the previous network state $v(t-1) := (v_1(t-1), \dots, v_N(t-1))$.

Incorporating this physical causality directly into the probabilistic model, let an initial state $v(0)$ be given. For each step $t = 1, \dots, T$ and neuron $i = 1, \dots, N$, define a local conditional transition distribution $\phi_i\big(v_i(t) \mid v(t-1), \theta\big)$ that is normalized on a single neuron:

\begin{equation}
\sum_{v_i(t)} \phi_i\!\left(v_i(t) \;\middle|\; v(t-1), \theta\right) \equiv 1 \qquad (\forall\, i, t, v(t-1), \theta).
\end{equation}

Combining these transitions with a normalized sensory observation model $\phi_{\mathrm{obs}}\big(x(t) \mid v(t), \theta\big)$ satisfying $\int \phi_{\mathrm{obs}}(x(t) \mid v(t), \theta)\,dx(t) \equiv 1$, we define the joint probability density of the causal state-space model over observations $x(1:T)$ and internal trajectories $v(1:T) := (v(1), \dots, v(T))$:

\begin{equation}
p_\theta\big(x(1:T), v(1:T) \mid v(0)\big) := \prod_{t=1}^{T} \underbrace{\phi_{\mathrm{obs}}\!\big(x(t) \mid v(t), \theta\big)}_{\text{observation model}} \prod_{i=1}^{N} \underbrace{\phi_i\!\big(v_i(t) \mid v(t-1), \theta\big)}_{\text{causal recurrent transition}}.
\end{equation}

\textbf{Why temporal causality preserves global normalization $Z(\theta) \equiv 1$ (intuition before algebra).} When neurons at the same time step condition on each other simultaneously, no variable can be summed out independently because it remains coupled inside other factors. Under causal conditioning (Eq. 7), however, \emph{variables at the final step $t = T$ appear only inside the step-$T$ factors}. We can therefore eliminate variables sequentially backward one step at a time from $t = T$ down to $t = 1$; because each neuron's conditional probability sums to one individually (Eq. 6), this backward elimination automatically preserves unit total mass. Let us verify this in two lines.

Integrating over $x(T)$ and summing over $v(T)$ involves only the $t = T$ factors:

\begin{equation}
\begin{aligned}
  &\sum_{v(T)} \int \phi_{\mathrm{obs}}\!\big(x(T) \mid v(T), \theta\big) \prod_{i=1}^{N} \phi_i\!\big(v_i(T) \mid v(T-1), \theta\big)\,dx(T) \\
  &\qquad = \sum_{v(T)} \prod_{i=1}^{N} \phi_i\!\big(v_i(T) \mid v(T-1), \theta\big) \\
  &\qquad = \prod_{i=1}^{N} \left(\sum_{v_i(T)} \phi_i\!\big(v_i(T) \mid v(T-1), \theta\big)\right) = 1.
  \end{aligned}
\end{equation}

The second equality holds because each factor $\phi_i$ at step $T$ depends only on its own variable $v_i(T)$ among step-$T$ variables, with zero simultaneous cyclic coupling. Repeating Eq. (8) sequentially for $t = T, T-1, \dots, 1$ establishes that for every parameter vector $\theta$,

\begin{equation}
\sum_{v(1:T)} \int p_\theta\big(x(1:T), v(1:T) \mid v(0)\big)\,dx(1:T) \;\equiv\; 1 \qquad \Longrightarrow \qquad Z(\theta) \equiv 1.
\end{equation}

As shown in Figure 2(a)--(b), no matter how intricate the bidirectional loops ($i \leftrightarrow j$) or multi-hop cycles ($i_1 \to i_2 \to \dots \to i_m \to i_1$) in the spatial connectivity graph $G = (V, E)$, introducing a finite transmission delay $\Delta t > 0$ makes every directed edge in the spatiotemporal graph point strictly forward in time from $(j, t-1)$ to $(i, t)$, forming a spatiotemporal DAG. Consequently, global partition functions $Z(\theta)$, Softmax, and negative-phase sampling vanish entirely while full recurrent computation across time is preserved.

\begin{figure}[htbp]
\centering
\includegraphics[width=\linewidth]{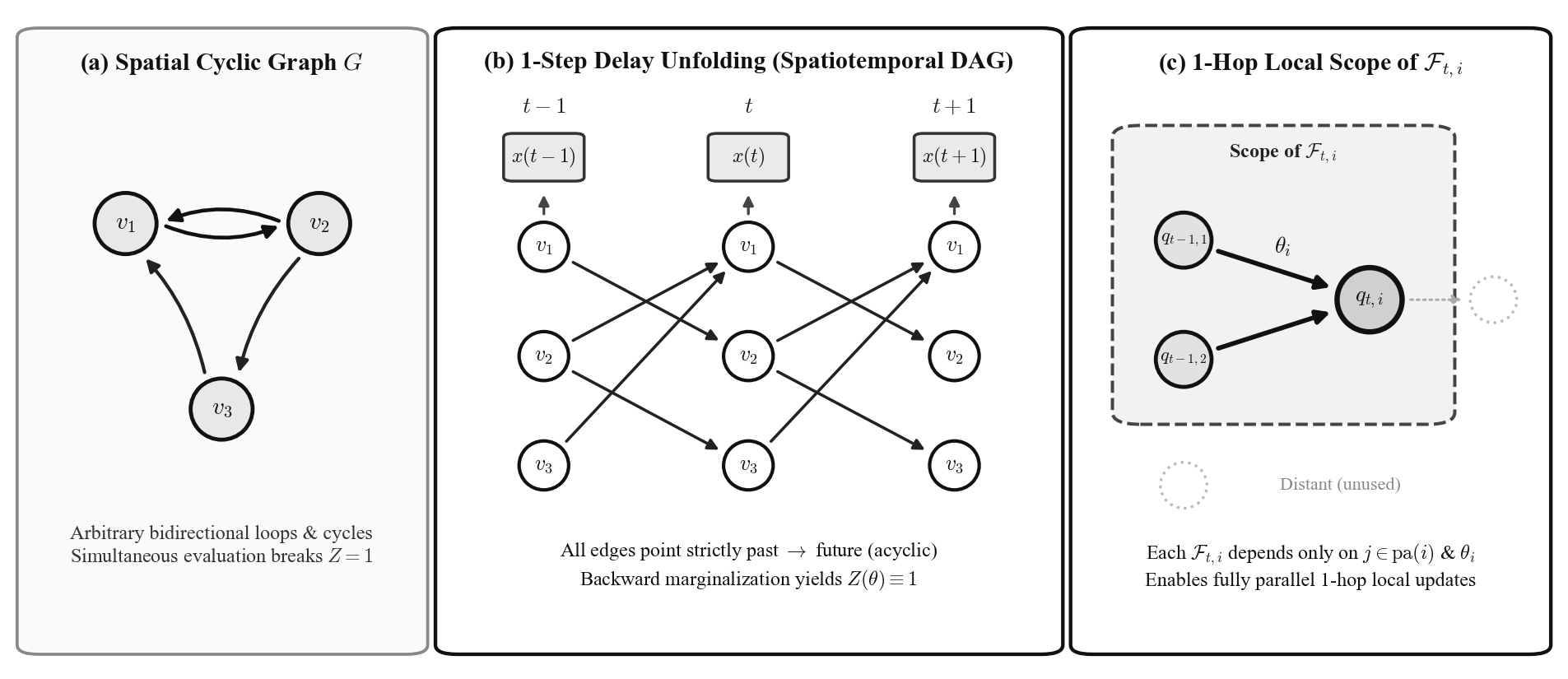}
\caption{Causal normalization via spatiotemporal DAG unfolding and 1-hop local scope of variational free energy. (a) Spatial connectivity graph $G$ permits arbitrary bidirectional loops ($v_1 \leftrightarrow v_2$) and cycles ($v_1 \to v_2 \to v_3 \to v_1$), which break normalization ($Z \neq 1$) if evaluated simultaneously. (b) Unfolding across time with 1-step delay $t-1 \to t$ makes all edges point strictly forward, forming a spatiotemporal DAG whose backward summation (marginalization) guarantees $Z(\theta) \equiv 1$. (c) Each local free-energy term $\mathcal{F}_{t,i}$ (Section 4.2) depends exclusively on $q_{t,i}$, direct parents $q_{t-1, j}$ ($j \in \mathrm{pa}(i)$), and local parameters $\theta_i$, leaving distant nodes unreferenced.}
\end{figure}

Notably, Eqs. (6)--(9) assume nothing about the functional form of $\phi_i$ or $\phi_{\mathrm{obs}}$. Whether individual neurons follow binary Bernoulli, continuous Gaussian, Poisson spiking, categorical, or heterogeneous mixed distributions across regions, single-neuron normalization (6) guarantees $Z(\theta) \equiv 1$---providing the theoretical foundation for both modality generality and arbitrary recurrence.

\section{Local Variational Free Energy Decomposition and Timescale-Separated Inference and Learning}

Equation (7) reconciles unit normalization with arbitrary recurrence. Yet an agent directly observes only the external sensory stream $x(1:T)$; the internal neural trajectory $v(1:T)$ consists of unobserved latent variables. We now show how variational free energy decomposes the global objective into a pure 1-hop local sum and how separating the timescales of fast activity updates and slow weight updates derives inference and learning from a single objective.

\subsection{Latent Marginalization and Variational Free Energy (Negative ELBO)}

\textbf{Why introduce variational free energy? (Problem first.)} Before writing equations, the obstacle we need to resolve has four clear steps: (1) our true target is the negative log-likelihood of observed data, $-\ln p_\theta(x(1:T) \mid v(0))$; (2) summing out (marginalizing) all possible unobserved latent trajectories, $p_\theta(x(1:T) \mid v(0)) = \sum_{v(1:T)} p_\theta(x(1:T), v(1:T) \mid v(0))$, places a sum inside the logarithm, blocking local decomposition across neurons (and exploding exponentially in state count); (3) we therefore introduce an auxiliary variational distribution $q(v)$; (4) switching to variational free energy pulls the expectation outside the logarithm, turning the objective into a sum of strictly local 1-hop terms.

Concretely, let $q(v)$ be any auxiliary probability distribution over internal trajectories ($\sum_v q(v) = 1, q(v) > 0$), and apply Jensen's inequality to the convex function $-\ln(\cdot)$:

\begin{equation}
\begin{aligned}
  -\ln p_\theta\big(x(1:T) \mid v(0)\big) &= -\ln \sum_v q(v)\,\frac{p_\theta(x, v \mid v(0))}{q(v)} \\
  &\le \mathbb{E}_{q(v)}\!\left[-\ln p_\theta\big(x, v \mid v(0)\big)\right] + \mathbb{E}_{q(v)}[\ln q(v)] =: \mathcal{F}(q, \theta).
  \end{aligned}
\end{equation}

The upper bound $\mathcal{F}(q, \theta)$ is the \emph{variational free energy} (Neal \& Hinton, 1998), identical to the negative evidence lower bound ($-\mathrm{ELBO}$) familiar in machine learning. Substituting Bayes' rule $p_\theta(x, v \mid v(0)) = p_\theta(x \mid v(0))\,p_\theta(v \mid x, v(0))$ into Eq. (10) and pulling the $v$-independent marginal term outside the expectation gives the exact identity

\begin{equation}
\begin{aligned}
  \mathcal{F}(q, \theta) &= \mathbb{E}_{q(v)}\!\left[\ln\frac{q(v)}{p_\theta(x \mid v(0))\,p_\theta(v \mid x, v(0))}\right] \\
  &= -\ln p_\theta\big(x(1:T) \mid v(0)\big) + \mathbb{E}_{q(v)}\!\left[\ln\frac{q(v)}{p_\theta(v \mid x, v(0))}\right] \\
  &= \underbrace{-\ln p_\theta\big(x(1:T) \mid v(0)\big)}_{\text{negative log-likelihood}} \;+\; \underbrace{\mathrm{KL}\!\Big(q(v) \;\big\|\; p_\theta\big(v \mid x(1:T), v(0)\big)\Big)}_{\text{posterior gap (non-negative)}}.
  \end{aligned}
\end{equation}

Equation (11) explains transparently why minimizing a single objective $\mathcal{F}(q, \theta)$ accomplishes both inference and learning. Holding $\theta$ fixed and reducing $\mathcal{F}(q, \theta)$ with respect to $q$ leaves the first term constant and shrinks the KL divergence, driving $q(v)$ toward the true posterior $p_\theta(v \mid x, v(0))$ (Bayesian inference). Holding $q$ fixed and reducing $\mathcal{F}(q, \theta)$ with respect to $\theta$ tightens the upper bound on the negative log-likelihood, moving the model distribution $p_\theta(x)$ toward $P_{\mathrm{true}}(x)$ (density learning).

\subsection{Complete 1-Hop Local Decomposition Under Causal Factorization}

Choosing a fully factorized mean-field variational distribution across time steps and neurons,

\begin{equation}
q\big(v(1:T)\big) := \prod_{t=1}^{T} \prod_{i=1}^{N} q_{t,i}\big(v_i(t)\big),
\end{equation}

and substituting Eqs. (7) and (12) into Eq. (10), the logarithm inside the expectation converts all products over time and neurons into sums:

\begin{equation}
\begin{aligned}
  \mathcal{F}(q, \theta) = \sum_{t=1}^{T} \Bigg\{ &\mathbb{E}_q\!\left[-\ln \phi_{\mathrm{obs}}\!\big(x(t) \mid v(t), \theta\big)\right] \\
  &+ \sum_{i=1}^{N} \Big(\mathbb{E}_q\!\left[-\ln \phi_i\!\big(v_i(t) \mid v(t-1), \theta\big)\right] + \mathbb{E}_{q_{t,i}}[\ln q_{t,i}(v_i(t))]\Big) \Bigg\}.
  \end{aligned}
\end{equation}

Inspecting Eq. (13) (Figure 2(c)), the contribution of neuron $i$ at step $t$, $\mathcal{F}_{t,i} := \mathbb{E}_q[-\ln \phi_i(v_i(t) \mid v(t-1), \theta)] + \mathbb{E}_{q_{t,i}}[\ln q_{t,i}(v_i(t))]$, depends solely on neuron $i$'s own distribution $q_{t,i}$, the previous-step distributions $q_{t-1, j}$ of its direct presynaptic parents $j \in \mathrm{pa}(i)$, and the local synaptic parameters $\theta_i$ attached to neuron $i$. Likewise, the observation term depends only on neurons and weights directly coupled to the sensory boundary. Thus $\mathcal{F}(q, \theta)$ is a pure 1-hop local sum containing neither global partition functions nor multi-layer compositions. Restricting $q$ to the factorized mean-field family (12) introduces a non-zero posterior approximation gap $\mathrm{KL}(q \,\|\, p_\theta(v \mid x, v(0)))$, representing a deliberate trade-off that secures strict physical locality.

\subsection{Unified Local Gradient Descent and Timescale Separation}

Equation (13) provides a single 1-hop local objective $\mathcal{F}(q, \theta)$ that the circuit seeks to minimize. In standard machine learning, differentiable objectives are minimized by gradient descent; treating time $t$ as continuous, a gradient-descent step $\Delta z = -\eta\,\partial \mathcal{F}/\partial z$ can be written as a dynamical equation of motion descending the free-energy potential $\mathcal{F}$: $\tau\,dz/dt = -\partial \mathcal{F}/\partial z$.

In conventional neural networks, gradient descent is applied only to weights $\theta$, while activations are computed by a fixed forward formula. Here, $\mathcal{F}(q, \theta)$ contains both the per-input neural states $q$ and the connection parameters $\theta$ as variables of the same local objective. Applying local gradient descent to all variables $(q, \theta)$ with separated update speeds (timescale separation) yields

\begin{equation}
\tau_q \frac{dq}{dt} = -\frac{\partial \mathcal{F}(q, \theta)}{\partial q}, \qquad \tau_\theta \frac{d\theta}{dt} = -\frac{\partial \mathcal{F}(q, \theta)}{\partial \theta} \qquad (\tau_q \ll \tau_\theta).
\end{equation}

Here $\tau_q, \tau_\theta > 0$ are relaxation timescales (analogous to inverse learning rates in gradient descent). Setting the state update rate much faster than the parameter update rate ($\tau_q \ll \tau_\theta$) causes $q$ to settle rapidly for each incoming input $x(t)$ while $\theta$ remains nearly stationary (corresponding to the E-step of Variational EM, i.e., inference), followed by a small downhill update to $\theta$ (the M-step, i.e., learning). Both inference and learning thus operate within a single local gradient-descent framework.

\textbf{Correspondence with classical state-space models.} Depending on the choice of local factors $\phi_i, \phi_{\mathrm{obs}}$, Eqs. (13)--(14) connect directly to classical statistical state-space models: linear Gaussian transitions and observations map $q$-relaxation to Kalman smoothing/filtering and $\theta$-updates to system identification, while a single discrete categorical state maps Eq. (14) to the Baum--Welch (EM) algorithm for hidden Markov models (HMMs). Our framework extends these ideas to $N$ distributed neurons on an arbitrary cyclic graph while keeping every computation strictly 1-hop local. While the slow persistence of $\theta$ offers a computational analogy to long-term memory, biological memory involves diverse mechanisms beyond synaptic gradient descent (such as hippocampal replay and structural plasticity); we therefore treat Eq. (14) specifically as a computational model of inference and parameter learning.

\begin{table}[htbp]
\centering
\footnotesize
\setlength{\tabcolsep}{4.5pt}
\caption{The four pillars of Part I (General Theory) and the problem each resolves.}
\begin{tabularx}{\linewidth}{>{\raggedright\arraybackslash}p{3.4cm}>{\raggedright\arraybackslash}p{4.3cm}>{\raggedright\arraybackslash}X}
\toprule
Theoretical Pillar & Equations & Problem Resolved and Core Role \\
\midrule
1. Normalized density estimation & Eqs. (1)--(2) & Formulates label-free learning as $\mathrm{KL}(P_{\mathrm{true}} \,\|\, p_\theta)$ minimization, preventing trivial collapse \\
2. Causal temporal conditioning & Eqs. (6)--(9) & Converts arbitrary cyclic spatial graphs into spatiotemporal DAGs, ensuring $Z(\theta) \equiv 1$ \\
3. Variational free energy split & Eqs. (10)--(13) & Unwraps the log-sum over latents, decomposing the global objective into a 1-hop local sum \\
4. Uniform rule \& timescale split & Eq. (14) & Links fast activity updates (inference) and slow weight updates (learning) on one shared local objective \\
\bottomrule
\end{tabularx}
\end{table}

\begin{quote}
\small
\textbf{Summary of Part I (General Theory) and Preview of Part II:} The four pillars in Table 3 hold without assuming any specific distribution family for $\phi_i$ or $\phi_{\mathrm{obs}}$ (Part I: what holds generally and under what conditions). Note that Eqs. (13)--(14) define a \emph{full-trajectory objective} over the entire sequence $x(1:T)$, corresponding to \emph{offline smoothing} that uses both past and future information. In Part II, we plug a concrete distribution choice (Bernoulli + Gaussian) into this framework and sequentially minimize the time-localized step-$t$ free energy $\mathcal{F}_t^{\mathrm{upper}}$ (\emph{online causal filtering}, Sections 5.3 and 6.3) to obtain a minimal real-time $O(1)$-memory implementation.
\end{quote}

\clearpage

\begin{center}\large\textbf{Part II: Concrete Instantiation and Online Implementation (Worked Example, $\nabla\mathcal{F}$ Rules, and Algorithm)}\end{center}

\section{Worked Instantiation: Bernoulli Cortex and Gaussian Sensory Layer via Local Quadratic Bound}

The general theory developed in Part I places no restriction on the functional form of each neuron's conditional distribution $\phi_i$ or the observation model $\phi_{\mathrm{obs}}$. Any distribution family satisfying single-neuron normalization (Eq. 6)---continuous Gaussian, binary Bernoulli, Poisson, categorical, or heterogeneous mixtures---may be plugged into the local variational free energy $\mathcal{F}(q, \theta)$ (Eq. 13), and every state and synaptic update equation follows mechanically by applying gradient descent (Eq. 14) to $\mathcal{F}(q, \theta)$.

The goal of Part II is to show explicitly what update equations and online implementation emerge when a concrete distribution family is substituted into the general theory. To keep universal theoretical requirements clearly separated from our specific design choice, Table 4 contrasts Part I and Part II side by side.

\begin{table}[htbp]
\centering
\footnotesize
\setlength{\tabcolsep}{4.5pt}
\caption{Contrast between Part I (General Theory) and Part II (Worked Example). Bernoulli and Gaussian distributions are not requirements of the general theory, but concrete choices used to derive explicit update equations.}
\begin{tabularx}{\linewidth}{>{\raggedright\arraybackslash}p{3.4cm}>{\raggedright\arraybackslash}p{4.3cm}>{\raggedright\arraybackslash}X}
\toprule
Aspect & Part I: General Theory (Distribution-Agnostic) & Part II: Concrete Worked Example \\
\midrule
Internal neuron distribution $\phi_i$ & Any single-neuron normalized distribution family & Binary Bernoulli distribution (Eq. 15) \\
Sensory / observation model $\phi_{\mathrm{obs}}$ & Any single-neuron normalized distribution family & Continuous Gaussian (two-stage $\phi_0, \phi_s$) \\
Local objective & Full-trajectory variational free energy $\mathcal{F}(q,\theta)$ (Eq. 13) & Sampling-free local quadratic upper bound $\mathcal{F}_t^{\mathrm{upper}}$ (Eq. 19) \\
Update rules \& execution mode & Unified local GD with timescale split (Eq. 14, full trajectory) & Eqs. (23)--(26) + online causal filtering (Algorithm 1) \\
\bottomrule
\end{tabularx}
\end{table}

We proceed in three clear stages: (1) defining the minimal example setup, concrete $\phi_i, \phi_{\mathrm{obs}}$, and time-localized quadratic upper bound $\mathcal{F}_t^{\mathrm{upper}}$ (this section), (2) differentiating $\mathcal{F}_t^{\mathrm{upper}}$ with respect to every variable and contrasting online causal filtering with offline smoothing (Section 6), and (3) mapping each derived term to conventional ML counterparts (Figure 4, Table 5) and presenting the minimal $O(1)$-memory online algorithm and reference code (Section 7).

\subsection{Minimal Example Setup and Local Distribution Definitions}

In the general theory of Part I, both the connectivity topology (whether neurons are partitioned into layers or connected bidirectionally without distinction) and the choice of per-neuron probability distributions are completely arbitrary. Purely to keep the worked derivation and minimal implementation concrete and easy to follow, we adopt a simple example setup consisting of continuous units $e_s(t) \in \mathbb{R}^{N_s}$ (Gaussian; referred to below as the "sensory layer" for convenience) coupled to the continuous observation $x(t) \in \mathbb{R}^D$ and $N$ binary recurrent units $v(t) \in \{0, 1\}^N$ (Bernoulli; referred to as "cortical neurons") with arbitrary bidirectional cyclic links. Figure 3 summarizes the variable placement used in this example.

\begin{figure}[htbp]
\centering
\includegraphics[width=\linewidth]{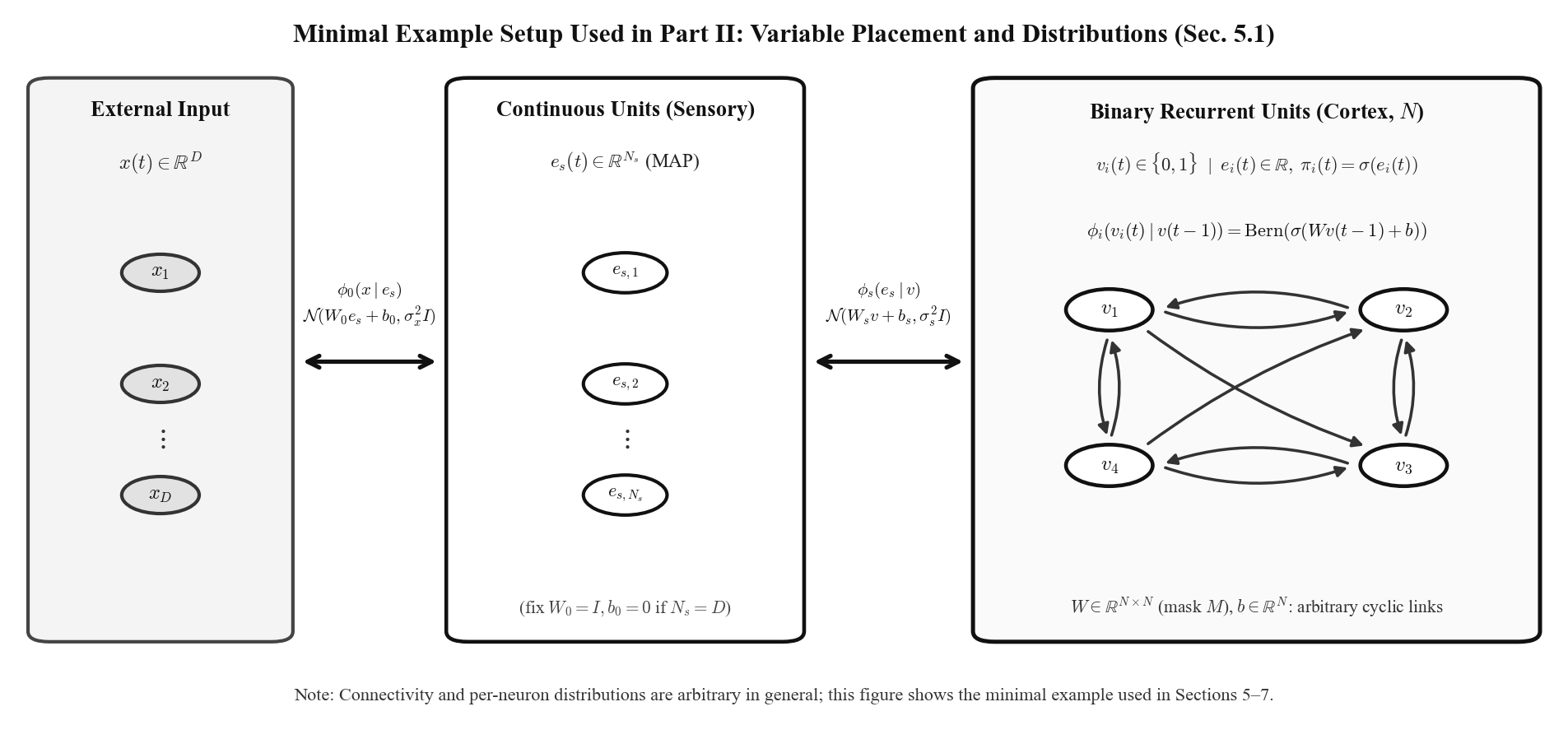}
\caption{Minimal example setup showing variable placement, local distributions ($\phi_0, \phi_s, \phi_i$), and weights ($W_0, W_s, W$) used in Sections 5--7. Connectivity and distribution choices are arbitrary in general; this setup is chosen solely to make the worked derivation concise.}
\end{figure}

Following Figure 3, we factor the observation model $\phi_{\mathrm{obs}}$ of Eq. (7) as $\phi_{\mathrm{obs}}(x(t), e_s(t) \mid v(t)) = \phi_0(x(t) \mid e_s(t))\,\phi_s(e_s(t) \mid v(t))$ and collect the slow parameters into $\theta := (W, b, W_s, b_s, W_0, b_0)$:

\begin{itemize}
\item \textbf{Recurrent cortical transition $\phi_i$ (Bernoulli):} Let $W = (W_{ij}) \in \mathbb{R}^{N \times N}$ be the recurrent weight matrix ($W_{ij}$ from presynaptic neuron $j$ to postsynaptic neuron $i$) and $b = (b_i) \in \mathbb{R}^N$ the bias vector. With the logistic sigmoid $\sigma(z) := (1 + e^{-z})^{-1}$, define the \emph{presynaptic input} $u_i(v) := \sum_{j=1}^N W_{ij} v_j(t-1) + b_i$ and \emph{conditional firing probability} $\hat{p}_i(v) := \sigma(u_i(v))$, setting
\begin{equation}
\begin{aligned}
    \phi_i\big(v_i(t) \mid v(t-1), \theta\big) &= \hat{p}_i(v)^{v_i(t)}\big(1 - \hat{p}_i(v)\big)^{1 - v_i(t)}, \\
    \hat{p}_i(v) &= \sigma\!\left(\sum_{j=1}^{N} W_{ij} v_j(t-1) + b_i\right).
    \end{aligned}
\end{equation}
Equation (15) permits arbitrary excitatory ($W_{ij} > 0$) and inhibitory ($W_{ij} < 0$) weights while satisfying single-neuron normalization $\hat{p}_i(v) + (1 - \hat{p}_i(v)) \equiv 1$ for all $i, t, v(t-1), \theta$ (extending the conditional distribution of sigmoid belief networks (Neal, 1992) to arbitrary cyclic graphs via temporal causality).
\item \textbf{Sensory decoder $\phi_s$ and observation model $\phi_0$ (Gaussian):} Define cortical-to-sensory decoding as $\phi_s(e_s(t) \mid v(t)) = \mathcal{N}(e_s(t) \mid W_s v(t) + b_s, \sigma_s^2 I)$ (variance $\sigma_s^2 > 0$, weights $W_s \in \mathbb{R}^{N_s \times N}$, bias $b_s \in \mathbb{R}^{N_s}$) and sensory-to-input observation as $\phi_0(x(t) \mid e_s(t)) = \mathcal{N}(x(t) \mid W_0 e_s(t) + b_0, \sigma_x^2 I)$ (variance $\sigma_x^2 > 0$, weights $W_0 \in \mathbb{R}^{D \times N_s}$, bias $b_0 \in \mathbb{R}^D$). Whenever $N_s = D$, fixing $W_0 = I, b_0 = 0$ suffices for $e_s(t)$ to track $x(t)$ directly and relay prediction errors to the cortex.
\item \textbf{Concrete variational distribution $q$:} For each binary cortical spike $v_i(t)$, choose an independent Bernoulli factor
\begin{equation}
q_{t,i}\big(v_i(t)\big) = \pi_i(t)^{v_i(t)}\big(1 - \pi_i(t)\big)^{1 - v_i(t)}, \qquad \pi_i(t) := \sigma\big(e_i(t)\big),
\end{equation}
parameterized by the continuous cortical membrane potential $e_i(t) \in \mathbb{R}$ (collectively $e$). For the continuous sensory layer $e_s(t)$, rather than tracking a full distribution, we represent it by its single most likely value---a point-mass (MAP) approximation concentrated at $e_s(t)$---so the sensory layer carries no entropy term and reduces to direct quadratic error minimization.
\end{itemize}

\subsection{The Computation Bottleneck and Sampling-Free Quadratic Upper Bound}

Substituting Eqs. (15)--(16) directly into Part I's variational free energy (Eq. 13) exposes a single practical bottleneck: the cortical term contains $\mathbb{E}_q[\ln(1 + e^{u_i(v)})]$, an expectation of a nonlinear function over binary spikes $v_j(t-1) \in \{0, 1\}$, which has no simple closed form. Discrete-latent VAEs typically handle this via sampling-based gradient approximations (such as REINFORCE or Gumbel-Softmax), at the cost of variance and temperature tuning.

To keep the implementation completely sampling-free and closed-form, we make two clean replacements. Dropping time subscripts where clear, define the mean presynaptic input $\bar{u}_i := \sum_{j=1}^N W_{ij}\pi_j(t-1) + b_i$, the mean-field predicted firing probability $\hat{p}_i := \sigma(\bar{u}_i)$, and the naive mean-field Bernoulli KL divergence (obtained by substituting $v_j \to \pi_j$ directly):

\begin{equation}
\mathcal{F}_i^{\mathrm{MF}} := \pi_i \ln\frac{\pi_i}{\hat{p}_i} + (1 - \pi_i)\ln\frac{1 - \pi_i}{1 - \hat{p}_i}.
\end{equation}

Because $\ln(1 + e^u)$ is strictly convex, $\mathcal{F}_i^{\mathrm{MF}}$ alone underestimates the true free energy $\mathcal{F}_i^{\mathrm{exact}}$. However, the curvature of the softplus function $\ln(1 + e^u)$ never exceeds $1/4$ anywhere on $\mathbb{R}$ (Jaakkola \& Jordan, 1997), so adding $\frac{1}{8}$ of the presynaptic input variance $V_i := \sum_{j=1}^N W_{ij}^2 \pi_j(t-1)(1 - \pi_j(t-1))$ restores a valid, closed-form upper bound without sampling. For the Gaussian sensory decoder, the negative log-density is already quadratic in $v_j$, so its expectation splits without approximation into mean squared error plus a variance term (step-by-step algebra is provided in Appendix A):

\begin{equation}
\begin{aligned}
  \text{Cortical Bernoulli:}\quad & \mathcal{F}_i^{\mathrm{exact}} \;\le\; \mathcal{F}_i^{\mathrm{MF}} + \frac{1}{8}\sum_{j=1}^{N} W_{ij}^2\,\pi_j(t-1)\big(1 - \pi_j(t-1)\big), \\
  \text{Sensory Gaussian:}\quad & \frac{1}{2\sigma_s^2}\,\mathbb{E}_q\!\left[\big(e_{s,r} - \textstyle\sum_j W_{s,rj}v_j - b_{s,r}\big)^2\right] \\
  &\qquad = \frac{(e_{s,r} - \bar{e}_{s,r})^2}{2\sigma_s^2} + \frac{1}{2\sigma_s^2}\sum_{j=1}^{N} W_{s,rj}^2\,\pi_j(1 - \pi_j),
  \end{aligned}
\end{equation}

where $\bar{e}_{s,r}(t) := \sum_{j=1}^N W_{s,rj}\pi_j(t) + b_{s,r}$ is the cortical prediction of the sensory layer. Every expectation over binary spikes is now expressed as a smooth elementary function of continuous firing probabilities $\pi_i(t) = \sigma(e_i(t))$ (see Appendix A and Figure 7 for numerical verification of the bound).

\subsection{Time-Localized Objective $\mathcal{F}_t^{\mathrm{upper}}$: Term-by-Term Meaning and Next Step}

Combining Eq. (18) with the Gaussian observation term $-\ln \phi_0(x(t) \mid e_s(t)) = \frac{1}{2\sigma_x^2}\|x(t) - W_0 e_s(t) - b_0\|^2 + \mathrm{const}$ expresses the full-trajectory upper bound as a sum over time steps, $\mathcal{F}^{\mathrm{upper}} = \sum_{t=1}^{T} \mathcal{F}_t^{\mathrm{upper}}$. For online inference and learning, when observation $x(t)$ arrives at step $t$, we treat the already-inferred previous state $\pi(t-1)$ (from $x(1:t-1)$) as fixed prior information and directly minimize the time-localized step-$t$ variational free energy $\mathcal{F}_t^{\mathrm{upper}}\big(e(t), e_s(t), \theta \mid \pi(t-1)\big)$ (its link to the probability chain rule is detailed in Section 6.3):

\begin{equation}
\begin{aligned}
  \mathcal{F}_t^{\mathrm{upper}}\big(e(t), e_s(t), \theta \mid \pi(t-1)\big) &:= \underbrace{\frac{\|x(t) - W_0 e_s(t) - b_0\|^2}{2\sigma_x^2}}_{\text{(A) Observation fit (MSE)}} \\
  &\quad + \sum_{r=1}^{N_s} \underbrace{\left[\frac{(e_{s,r}(t) - \bar{e}_{s,r}(t))^2}{2\sigma_s^2} + \frac{1}{2\sigma_s^2}\sum_{j=1}^{N} W_{s,rj}^2\,\pi_j(t)\big(1-\pi_j(t)\big)\right]}_{\text{(B) Sensory decoder MSE} \;+\; \text{automatic } L_2 \text{ penalty}} \\
  &\quad + \sum_{i=1}^{N} \underbrace{\left[\mathcal{F}_i^{\mathrm{MF}} + \frac{1}{8}\sum_{j=1}^{N} W_{ij}^2\,\pi_j(t-1)\big(1-\pi_j(t-1)\big)\right]}_{\text{(C) Temporal prediction KL} \;+\; \text{automatic } L_2 \text{ penalty}}.
  \end{aligned}
\end{equation}

Read in standard machine learning terms, Eq. (19) is the sum of three familiar building blocks:

\begin{itemize}
\item \textbf{Block (A) Observation fit:} Mean squared error pulling the sensory state $e_s(t)$ toward the incoming data $x(t)$ (reducing to $\|x(t) - e_s(t)\|^2/(2\sigma_x^2)$ when $W_0 = I, b_0 = 0$).
\item \textbf{Block (B) Sensory decoder MSE + automatic $L_2$:} Reconstruction loss of a linear decoder mapping cortical state $\pi(t)$ to sensory space, paired with a variance-weighted $L_2$ regularizer on $W_s$.
\item \textbf{Block (C) Temporal prediction KL + automatic $L_2$:} Logistic/binary cross-entropy plus entropy ($\mathcal{F}_i^{\mathrm{MF}}$) predicting $\pi(t)$ from $\pi(t-1)$, paired with a variance-weighted $L_2$ regularizer on recurrent weights $W$.
\end{itemize}

Every step-$t$ state $(e(t), e_s(t))$ and connection parameter $(W, b, W_s, b_s, W_0, b_0)$ now sits inside one differentiable function $\mathcal{F}_t^{\mathrm{upper}}$. In Section 6, we compute $-\partial \mathcal{F}_t^{\mathrm{upper}} / \partial(\cdot)$ for each variable to obtain the inference and learning equations.

\section{Derivation of Local Update Equations ($\nabla \mathcal{F}_t^{\mathrm{upper}}$)}

We now differentiate the time-localized objective $\mathcal{F}_t^{\mathrm{upper}}$ in Eq. (19) with respect to (1) fast state variables ($e_i(t), e_{s,r}(t)$) and (2) slow synaptic parameters ($W_{ij}, b_i, W_{s,rj}, b_{s,r}$). Every update rule emerges as a combination of a 1-hop prediction error and an automatic variance-weighted $L_2$ term.

\subsection{Gradients for Membrane Potentials $e_i$ and Sensory Potentials $e_{s,r}$ (Fast Inference)}

Consider the membrane potential $e_i(t)$ of cortical neuron $i$ at step $t$, with $\pi_i(t) = \sigma(e_i(t))$. By the chain rule, $\partial \pi_i / \partial e_i = \pi_i(1 - \pi_i)$, so

\begin{equation}
\frac{\partial \mathcal{F}_t^{\mathrm{upper}}}{\partial e_i(t)} = \frac{\partial \mathcal{F}_t^{\mathrm{upper}}}{\partial \pi_i(t)}\,\pi_i(t)\big(1 - \pi_i(t)\big).
\end{equation}

Inspecting $\mathcal{F}_t^{\mathrm{upper}}$ in Eq. (19), $\pi_i(t)$ enters in only two places:

\begin{enumerate}
\item \textbf{Own temporal prediction KL term $\mathcal{F}_i^{\mathrm{MF}}$ (Block C of Eq. 19):} Differentiating Eq. (17) with respect to $\pi_i$, the $+1$ and $-1$ constants cancel, leaving the logit difference ($\sigma^{-1}(\pi_i) = e_i$, $\sigma^{-1}(\hat{p}_i) = \bar{u}_i$):
\begin{equation}
\frac{\partial \mathcal{F}_i^{\mathrm{MF}}}{\partial \pi_i} = \left(\ln\frac{\pi_i}{\hat{p}_i} + 1\right) - \left(\ln\frac{1 - \pi_i}{1 - \hat{p}_i} + 1\right) = e_i - \bar{u}_i.
\end{equation}

\item \textbf{Sensory reconstruction term (Block B of Eq. 19):} Define the precision-weighted sensory prediction error $\delta_{s,r}(t) := (e_{s,r}(t) - \bar{e}_{s,r}(t)) / \sigma_s^2$. Since $\partial \bar{e}_{s,r} / \partial \pi_i = W_{s,ri}$ and $\frac{d}{d\pi_i}[\pi_i(1-\pi_i)] = 1 - 2\pi_i$, we obtain
\begin{equation}
\begin{aligned}
    &\frac{\partial}{\partial \pi_i(t)} \sum_{r=1}^{N_s} \left[\frac{(e_{s,r} - \bar{e}_{s,r})^2}{2\sigma_s^2} + \frac{W_{s,ri}^2}{2\sigma_s^2}\pi_i(1-\pi_i)\right] \\
    &\qquad = -\sum_{r=1}^{N_s} \delta_{s,r}\,W_{s,ri} + \frac{1 - 2\pi_i}{2\sigma_s^2}\sum_{r=1}^{N_s} W_{s,ri}^2.
    \end{aligned}
\end{equation}

\end{enumerate}

Negating the sum of Eqs. (21)--(22) and substituting into Eq. (20) yields the fast online membrane-potential dynamics with timescale $\tau_e > 0$:

\begin{equation}
\tau_e \frac{de_i}{dt} = \pi_i(1-\pi_i)\Bigg[-e_i + \sum_{j=1}^{N} W_{ij}\pi_j(t-1) + b_i + \sum_{r=1}^{N_s} \delta_{s,r} W_{s,ri} - \frac{1 - 2\pi_i}{2\sigma_s^2}\sum_{r=1}^{N_s} W_{s,ri}^2\Bigg].
\end{equation}

While Eq. (23) omits discrete spike-reset discontinuities, each term has a direct formal correspondence with rate-based leaky integrate-and-fire (LIF) membrane dynamics: $-e_i$ is passive membrane leak, $\sum_j W_{ij}\pi_j(t-1) + b_i$ is presynaptic drive from step $t-1$, $\sum_r \delta_{s,r}W_{s,ri}$ is 1-hop prediction-error feedback from the directly connected sensory layer, and $-(1-2\pi_i)(\cdots)$ is a mild variance-sharpening bias nudging ambiguous probabilities away from $0.5$ toward $0$ or $1$. Similarly, differentiating Eq. (19) with respect to $e_{s,r}(t)$ gives the fast sensory relaxation equation ($\bar{x}(t) := W_0 e_s(t) + b_0$):

\begin{equation}
\tau_e \frac{de_s}{dt} = -\frac{e_s - \bar{e}_s}{\sigma_s^2} + \frac{1}{\sigma_x^2}\,W_0^\top\big(x(t) - \bar{x}(t)\big).
\end{equation}

\subsection{Gradients for Synaptic Weights and Biases (Slow Learning)}

Differentiating Eq. (19) with respect to all slow synaptic parameters ($W_{ij}, b_i, W_{s,rj}, b_{s,r}$) with timescale $\tau_W \gg \tau_e$: for recurrent weights $W_{ij}$, we have $\partial \mathcal{F}_i^{\mathrm{MF}} / \partial W_{ij} = (\hat{p}_i - \pi_i)\pi_j(t-1)$ and $\partial[\frac{1}{8}W_{ij}^2\pi_j(1-\pi_j)]/\partial W_{ij} = \frac{1}{4}W_{ij}\pi_j(1-\pi_j)$, giving

\begin{equation}
\begin{aligned}
  \tau_W \frac{dW_{ij}}{dt} &= \big(\pi_i(t) - \hat{p}_i(t)\big)\,\pi_j(t-1) - \frac{1}{4}\,W_{ij}\,\pi_j(t-1)\big(1 - \pi_j(t-1)\big), \\
  \tau_W \frac{db_i}{dt} &= \pi_i(t) - \hat{p}_i(t).
  \end{aligned}
\end{equation}

Likewise, differentiating Block (B) of Eq. (19) with respect to cortical-to-sensory weights $W_{s,rj}$ and biases $b_{s,r}$ yields

\begin{equation}
\begin{aligned}
  \tau_W \frac{dW_{s,rj}}{dt} &= \delta_{s,r}(t)\,\pi_j(t) - \frac{1}{\sigma_s^2}\,W_{s,rj}\,\pi_j(t)\big(1 - \pi_j(t)\big), \\
  \tau_W \frac{db_{s,r}}{dt} &= \delta_{s,r}(t).
  \end{aligned}
\end{equation}

Two properties of Eqs. (25)--(26) stand out. First, the leading term is \emph{prediction-error Hebbian plasticity}: classical co-activation ($+\pi_i\pi_j$; Hebb, 1949) minus the predicted component ($-\hat{p}_i\pi_j$), so learning automatically stops once the circuit predicts its own dynamics accurately. Second, the decay term $-\frac{1}{4}W_{ij}\pi_j(1-\pi_j)$ is not an ad-hoc regularizer but an \emph{automatic local $L_2$ weight decay} emerging directly from the quadratic upper bound (18). Because its coefficient scales with the presynaptic Bernoulli variance $\pi_j(1-\pi_j)$, uncertain inputs ($\pi_j \approx 0.5$) are strongly regularized to prevent overfitting, while confident, established pathways ($\pi_j \approx 0$ or $1$) experience negligible decay.

\subsection{Justification of Time Localization (Online Causal Filtering) and Contrast with Offline Smoothing}

Because Eqs. (23)--(26) were obtained directly by differentiating the time-localized objective $\mathcal{F}_t^{\mathrm{upper}}$ (Eq. 19), they require no future ($t+1$) information. Why does minimizing $\mathcal{F}_t^{\mathrm{upper}}$ sequentially at each step still train the circuit over the whole sequence? The answer comes from the probability chain rule, which decomposes the full-sequence negative log-likelihood into a sum of one-step-ahead predictive negative log-likelihoods:

\begin{equation}
-\ln p_\theta\big(x(1:T) \mid v(0)\big) \;=\; \sum_{t=1}^{T} \Big[-\ln p_\theta\big(x(t) \mid x(1:t-1), v(0)\big)\Big].
\end{equation}

Holding the already-inferred previous state $q_{t-1}$ (from $x(1:t-1)$) fixed as a prior, the variational upper bound on the newly arrived observation's surprisal $-\ln p_\theta(x(t) \mid x(1:t-1), v(0))$ is precisely $\mathcal{F}_t^{\mathrm{upper}}(q_t, \theta \mid q_{t-1})$ in Eq. (19). Relaxing $\pi(t)$ via Eqs. (23)--(24) and updating weights via Eqs. (25)--(26) at each step (online causal filtering) therefore directly minimizes the one-step predictive variational free energy online with constant $O(1)$ temporal memory.

\begin{quote}
\small
\textbf{Contrast with Offline Smoothing (when future terms appear):} If one instead prerecorded the entire sequence $x(1:T)$ and optimized the full sum $\sum_{t=1}^T \mathcal{F}_t^{\mathrm{upper}}$ \emph{jointly} over $q_1, \dots, q_T$ (offline smoothing), differentiating with respect to $\pi_i(t)$ would also pick up a future feedback term $+\sum_k (\pi_k(t+1) - \hat{p}_k(t+1))W_{ki} - \frac{1-2\pi_i}{8}\sum_k W_{ki}^2$ inside the bracket of Eq. (23). Online causal filtering (Eq. 23 and Algorithm 1) foregoes retroactive hindsight revision of past states $q_{t-1}$ in exchange for strictly causal, constant $O(1)$ real-time operation.
\end{quote}

\section{Correspondence with Conventional ML and Online Implementation}

This section maps the update equations derived in Section 6 (Eqs. 23--26) onto their counterparts in conventional machine learning (Figure 4 and Table 5), followed by the discrete-time online algorithm and minimal reference implementation. Readers focused primarily on theory may read Section 7.1 and continue to Section 8; readers implementing the circuit can follow Sections 7.2--7.4 in order (execution flow Figure 5 $\to$ Algorithm 1 $\to$ NumPy reference code $\to$ diagnostics).

\subsection{Term-by-Term Correspondence Between Derived Local Rules and Conventional ML}

Figure 4 summarizes the full Part II pipeline---from the distribution-agnostic Part I recipe to the concrete Bernoulli--Gaussian update rules (top)---alongside a term-by-term mapping to standard machine learning gradients and mechanisms (bottom). Their structural differences and correspondences organize cleanly along five axes:

\begin{figure}[htbp]
\centering
\includegraphics[width=\linewidth]{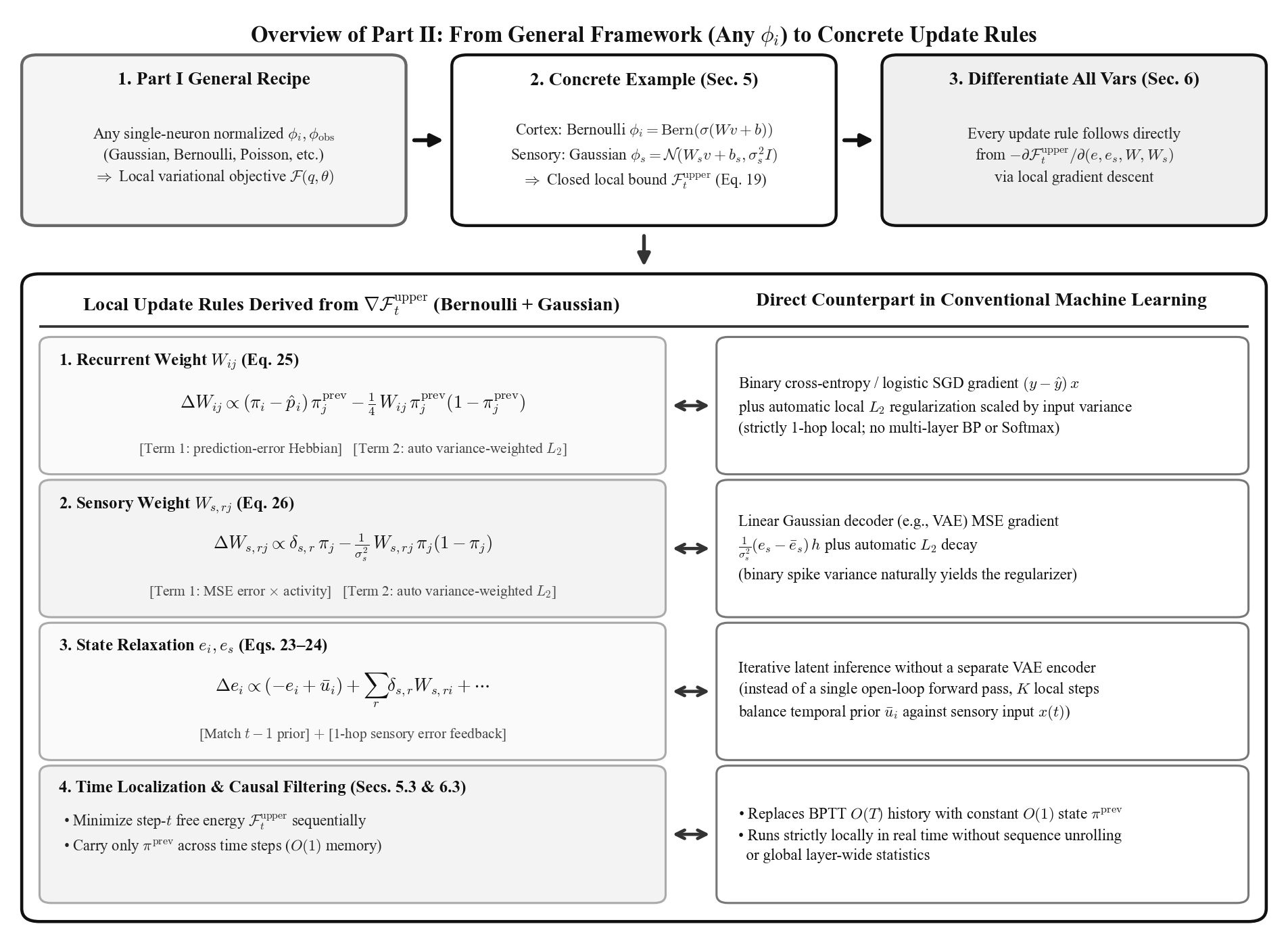}
\caption{Overview of Part II (top) and term-by-term correspondence between local update rules derived from $\nabla \mathcal{F}_t^{\mathrm{upper}}$ and conventional machine learning (bottom). Top: plugging concrete normalized distributions (Bernoulli cortex + Gaussian sensory layer) into Part I's general objective and differentiating yields Eqs. (23)--(26) directly. Bottom: recurrent weight updates $W_{ij}$ match logistic/binary cross-entropy SGD plus automatic variance-weighted $L_2$ decay; sensory weight updates $W_{s,rj}$ match linear Gaussian decoder MSE gradients plus automatic $L_2$ decay; state updates $e_i, e_s$ correspond to iterative latent inference without a separate VAE encoder.}
\end{figure}

\begin{itemize}
\item \textbf{1. Connectivity topology (layered / unrolled vs. arbitrary cyclic graph):} MLPs, CNNs, VAEs, and Transformers assume directed acyclic layers, and BPTT unrolls RNNs into finite acyclic chains of length $T$. In our architecture, applying any binary connectivity mask $M \in \{0, 1\}^{N \times N}$ (e.g., $M_{ii} = 0$ to forbid self-loops, or sparse small-world / receptive-field masks) to $W \odot M$ supports bidirectional loops, lateral couplings, and arbitrary-length cycles natively without time unrolling.
\item \textbf{2. Inference mechanism (single open-loop forward pass vs. fast local iterative relaxation):} Standard feedforward networks and RNNs compute hidden states in a single open-loop pass. Here, each arriving input $x(t)$ triggers $K$ fast local relaxation steps that balance bottom-up sensory error $\delta_s$ against top-down/temporal prediction $\bar{u} = W\pi^{\mathrm{prev}} + b$, completing latent inference without a separate VAE encoder network.
\item \textbf{3. Credit assignment and parallelism (multi-hop BP / BPTT vs. 1-hop local plasticity):} Updating early weights in a conventional layered network (Figure 1(a)) requires transporting error gradients backward across many layers and time steps, inducing weight transport and backward locking. In our circuit (Figure 4), updating $W_{ij}$ requires only the postsynaptic prediction error $\delta_{c,i} = \pi_i - \hat{p}_i$ and previous presynaptic firing probability $\pi_j^{\mathrm{prev}}$, allowing fully parallel, strictly local updates across all synapses.
\item \textbf{4. Normalization and regularization (Softmax / ad-hoc $L_2$ vs. intrinsic local mechanisms):} Conventional ML combines separate mechanisms for probability normalization (Softmax) and weight regularization (ad-hoc $L_2$ decay). Here, probability normalization is maintained locally by temporal causality ($Z \equiv 1$), and variance-weighted $L_2$ decay emerges automatically from the quadratic upper bound (19).
\item \textbf{5. Temporal memory ($O(T)$ buffers / KV cache vs. $O(1)$ single-step state):} BPTT stores $T$ steps of hidden states and Transformers store full-context KV caches. Our circuit carries only the immediately preceding firing-probability vector $\pi^{\mathrm{prev}} := \pi(t-1)$ across steps---strictly $O(1)$ temporal memory---while storing long-term statistical regularities in $W$.
\end{itemize}

Table 5 provides a direct parameter-by-parameter dictionary linking the circuit's variables to familiar machine learning concepts.

\begin{table}[htbp]
\centering
\footnotesize
\setlength{\tabcolsep}{4.5pt}
\caption{Correspondence between variables/parameters of the proposed circuit and conventional machine learning models.}
\begin{tabularx}{\linewidth}{>{\raggedright\arraybackslash}p{3.4cm}>{\raggedright\arraybackslash}p{3.9cm}>{\raggedright\arraybackslash}X}
\toprule
Circuit Component & Symbol & Conventional ML Counterpart \\
\midrule
Sensory input \& continuous sensory layer & $x(t)$, $e_s(t)$ & Input vector and continuous input/reconstruction layer (MAP) \\
Cortical potential \& firing probability & $e(t)$, $\pi(t)$ & Pre-activation logits and hidden-layer activations (RNN state) \\
1-step delayed cortical state & $\pi^{\mathrm{prev}}$ & Previous RNN hidden state $h_{t-1}$ (with $O(1)$ memory, no BPTT) \\
Masked recurrent weights \& bias & $W \odot M$, $b$ & Masked recurrent transition matrix and bias vector \\
Cortical-to-sensory weights \& bias & $W_s$, $b_s$ & Generative decoder weights mapping latents to sensory space \\
Temporal prediction \& local error & $\hat{p}$, $\delta_c = \pi - \hat{p}$ & One-step-ahead prediction and local cross-entropy gradient \\
Variance-weighted decay term & $\frac{1}{4}W_{ij}\pi_j(1-\pi_j)$ & Automatic local $L_2$ weight decay weighted by presynaptic variance \\
Fast relaxation \& slow synaptic update & $\eta_e \gg \eta_W$ & Iterative latent inference (VAE / EBM) and parameter optimization \\
\bottomrule
\end{tabularx}
\end{table}

\subsection{Complete Discrete-Time Online Algorithm (Minimal Formulation)}

Discretizing Eqs. (23)--(26) via Euler steps (fast relaxation rate $\eta_e$, slow synaptic rate $\eta_W \ll \eta_e$) yields the minimal online learning procedure (Algorithm 1). Figure 5 summarizes the memory layout (tensor shapes) and 4-step execution loop for each incoming observation $x(t)$.

\begin{figure}[htbp]
\centering
\includegraphics[width=\linewidth]{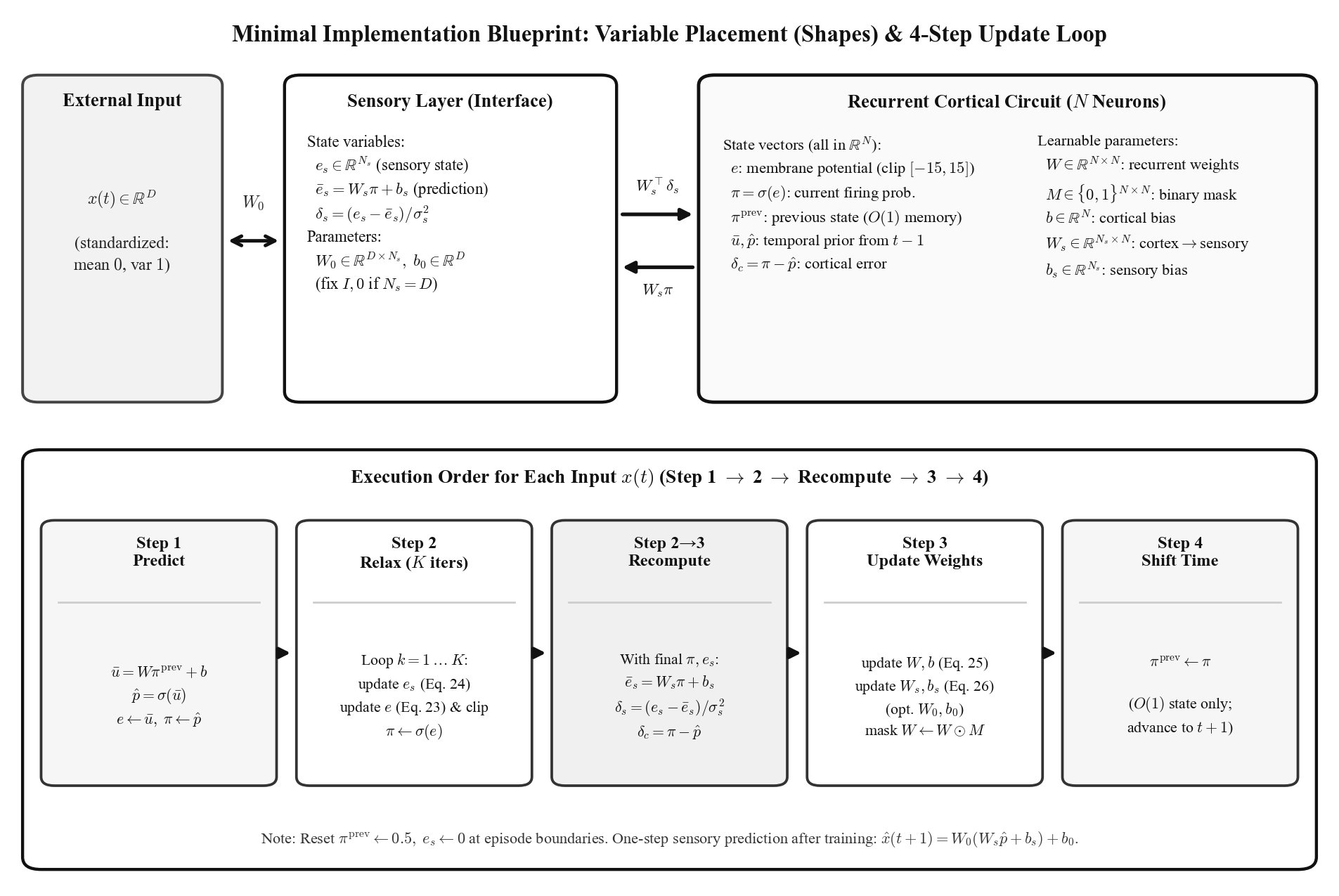}
\caption{Minimal implementation blueprint of the proposed circuit. \textbf{Top:} Exact placement and tensor shapes of all state variables ($x, e_s, e, \pi, \pi^{\mathrm{prev}}, \delta_c$) and connection parameters ($W_0, b_0, W_s, b_s, W, b, M$); when $N_s = D$, fixing $W_0 = I, b_0 = 0$ is sufficient. \textbf{Bottom:} The 4-step online update loop per observation $x(t)$, highlighting the Step 2 $\to$ Step 3 error recomputation and the single-step state shift $\pi^{\mathrm{prev}} \leftarrow \pi$.}
\end{figure}

\textbf{Parameters:} Recurrent weights $W \in \mathbb{R}^{N \times N}$ (masked by $M \in \{0,1\}^{N \times N}$, e.g. $M_{ii}=0$), bias $b \in \mathbb{R}^N$; cortical-to-sensory weights $W_s \in \mathbb{R}^{N_s \times N}$, bias $b_s \in \mathbb{R}^{N_s}$; sensory-to-input weights $W_0 \in \mathbb{R}^{D \times N_s}$, bias $b_0 \in \mathbb{R}^D$ (when $N_s = D$, fixing $W_0 = I, b_0 = 0$ is sufficient; for noiseless direct input $\sigma_x^2 \to 0$, one may further set $e_s \equiv x(t)$ and skip Step 2(b) and Step 3(c)).

\textbf{Initialization:} $W_{ij} \sim \mathcal{N}(0, 1/N)$ with $W \leftarrow W \odot M$, $W_{s,rj} \sim \mathcal{N}(0, 1/N)$; $b = 0, b_s = 0$. At the start of each sequence/episode, reset dynamic states: $\pi^{\mathrm{prev}} \leftarrow 0.5\,\mathbf{1}$, $e_s \leftarrow 0$.

\textbf{For each sensory input} $x(t) \in \mathbb{R}^D$ ($t = 1, 2, \dots$):

\textbf{1. Temporal prediction (from $t-1$):} $\bar{u} \leftarrow W \pi^{\mathrm{prev}} + b$, ~ $\hat{p} \leftarrow \sigma(\bar{u})$; initialize $e \leftarrow \bar{u}$, $\pi \leftarrow \hat{p}$.

\textbf{2. Fast inference / relaxation} ($K$ iterations with step size $\eta_e$):

(a) Sensory prediction: $\bar{x} \leftarrow W_0 e_s + b_0$, ~ $\bar{e}_s \leftarrow W_s \pi + b_s$, ~ $\delta_s \leftarrow (e_s - \bar{e}_s) / \sigma_s^2$.

(b) Sensory update: $e_s \leftarrow e_s + \eta_e \big[-\delta_s + W_0^\top (x(t) - \bar{x}) / \sigma_x^2\big]$.

(c) Cortical update (for each $i = 1, \dots, N$):

$e_i \leftarrow \mathrm{clip}\!\left(e_i + \eta_e\,\pi_i(1-\pi_i)\!\left[-e_i + \bar{u}_i + \sum_{r=1}^{N_s} \delta_{s,r} W_{s,ri} - \frac{1 - 2\pi_i}{2\sigma_s^2}\sum_{r=1}^{N_s} W_{s,ri}^2\right],\, -15,\, 15\right)$, ~ $\pi_i \leftarrow \sigma(e_i)$.

\textbf{3. Slow local synaptic learning} ($\eta_W \ll \eta_e$): First recompute final post-relaxation errors $\bar{x} \leftarrow W_0 e_s + b_0$, $\bar{e}_s \leftarrow W_s \pi + b_s$, $\delta_s \leftarrow (e_s - \bar{e}_s) / \sigma_s^2$, and $\delta_c \leftarrow \pi - \hat{p}$.

(a) Recurrent cortical weights \& biases:

$W_{ij} \leftarrow W_{ij} + \eta_W\,M_{ij}\!\left[\delta_{c,i}\pi_j^{\mathrm{prev}} - \frac{1}{4}\,W_{ij}\,\pi_j^{\mathrm{prev}}(1 - \pi_j^{\mathrm{prev}})\right]$, ~ $b_i \leftarrow b_i + \eta_W\,\delta_{c,i}$.

(b) Cortical-to-sensory weights \& biases:

$W_{s,rj} \leftarrow W_{s,rj} + \eta_W\!\left[\delta_{s,r}\pi_j - \frac{1}{\sigma_s^2}\,W_{s,rj}\,\pi_j(1 - \pi_j)\right]$, ~ $b_{s,r} \leftarrow b_{s,r} + \eta_W\,\delta_{s,r}$.

(c) Sensory-to-input weights \& biases (only if $W_0, b_0$ are learned rather than fixed to $I, 0$): set $\delta_x \leftarrow (x(t) - \bar{x}) / \sigma_x^2$,

$W_{0,dr} \leftarrow W_{0,dr} + \eta_W\,\delta_{x,d}\,e_{s,r}$, ~ $b_{0,d} \leftarrow b_{0,d} + \eta_W\,\delta_{x,d}$.

\textbf{4. Advance time:} $\pi^{\mathrm{prev}} \leftarrow \pi$.

\textbf{What happens inside one time step (intuitive walkthrough).} Suppose a single frame $x(t)$ of video or audio arrives. In \emph{Step 1}, the cortex generates a prior prediction $\hat{p}$ of what should happen next from its previous state $\pi^{\mathrm{prev}}$ and recurrent weights $W$. In \emph{Step 2}, this prediction is projected through decoder $W_s$ to the sensory layer ($\bar{e}_s = W_s\pi + b_s$) and compared with $x(t)$; the resulting sensory error $\delta_s$ iteratively corrects cortical membrane potentials $e$ over $K$ fast steps. In practice, because the leading positive factor $\pi_i(1-\pi_i)$ shrinks near $0$ or $1$ and can slow convergence, omitting this positive factor leaves the fixed point (where the bracket vanishes) completely unchanged. After Step 2 finishes, recomputing $\bar{x}, \bar{e}_s, \delta_s, \delta_c$ ensures Step 3 uses the exact relaxed state rather than a stale intermediate value. In \emph{Step 3}, each neuron compares its post-relaxation state $\pi_i$ against its prior prediction $\hat{p}_i$ to form the local surprise $\delta_{c,i} = \pi_i - \hat{p}_i$, and updates $W_{ij}$ and $W_{s,rj}$ (and optionally $W_0, b_0$) using only variables at the two connected cells. Finally, \emph{Step 4} overwrites $\pi^{\mathrm{prev}}$ for the next step.

\textbf{Representing multi-area and hierarchical topologies.} Because the connectivity mask $M \in \{0, 1\}^{N \times N}$ is arbitrary, multi-area or hierarchical circuits require no special update rules: bidirectional inter-area or inter-layer connections are simply encoded inside the same 1-step-delayed recurrent matrix $W \odot M$, keeping all computations strictly 1-hop sparse matrix--vector products.

\subsection{Minimal Runnable Reference Implementation, Verification, and Usage}

To make the architecture directly executable without ambiguity or external libraries beyond NumPy, Listing 1 gives a complete, self-contained reference implementation of Algorithm 1 (fixing $N_s = D, W_0 = I, b_0 = 0$ for clarity). Every line corresponds one-to-one with Figure 5 and Algorithm 1, requiring no autograd framework and zero sequence-length history buffers.

{\footnotesize
\begin{verbatim}
# Listing 1: Complete minimal NumPy implementation of Algorithm 1 (W0 = I, b0 = 0)
import numpy as np

def sigmoid(z):
    return 1.0 / (1.0 + np.exp(-np.clip(z, -15.0, 15.0)))

class LocalRecurrentCircuit:
    def __init__(self, D, N=64, M=None, sigma_x2=0.01, sigma_s2=0.02,
                 K=15, eta_e=0.2, eta_W=3e-2, seed=0):
        rng = np.random.default_rng(seed)
        self.D, self.N = D, N
        self.sx2, self.ss2 = sigma_x2, sigma_s2
        self.K, self.eta_e, self.eta_W = K, eta_e, eta_W
        self.eta_es = min(eta_e, 0.5 / (1.0 / sigma_s2 + 1.0 / sigma_x2))
        self.eta_Ws = eta_W * sigma_s2                   # Cancel 1/sigma_s2 scale
        self.M = (1.0 - np.eye(N)) if M is None else M.astype(float)
        self.W  = rng.normal(0.0, 1.0 / np.sqrt(N), (N, N)) * self.M
        self.b  = np.zeros(N)
        self.Ws = rng.normal(0.0, 1.0 / np.sqrt(N), (D, N))
        self.bs = np.zeros(D)
        self.reset_state()

    def reset_state(self):  # Call at sequence start
        self.pi_prev = np.full(self.N, 0.5)
        self.e_s = np.zeros(self.D)

    def predict_next(self):  # 1-step-ahead prediction
        p_hat = sigmoid(self.W @ self.pi_prev + self.b)
        return self.Ws @ p_hat + self.bs, p_hat

    def step(self, x, train=True):
        # Step 1: Temporal prediction from t-1
        u_bar = self.W @ self.pi_prev + self.b
        p_hat = sigmoid(u_bar)
        e, pi = np.clip(u_bar.copy(), -15.0, 15.0), p_hat.copy()
        # Step 2: Fast local inference / relaxation (K iterations)
        ws_col_sq = np.sum(self.Ws ** 2, axis=0)
        for _ in range(self.K):
            e_s_bar = self.Ws @ pi + self.bs
            delta_s = (self.e_s - e_s_bar) / self.ss2
            self.e_s += self.eta_es * (-delta_s + (x - self.e_s) / self.sx2)
            grad_e = (-e + u_bar + self.Ws.T @ delta_s
                      - ((1.0 - 2.0 * pi) / (2.0 * self.ss2)) * ws_col_sq)
            # Omitting pi*(1-pi) keeps the fixed point and avoids slowdown (Sec. 7.2)
            e = np.clip(e + self.eta_e * grad_e, -15.0, 15.0)
            pi = sigmoid(e)
        # Recompute post-relaxation errors for Step 3
        e_s_bar = self.Ws @ pi + self.bs
        delta_s = (self.e_s - e_s_bar) / self.ss2
        delta_c = pi - p_hat
        if train:
            # Step 3: Slow local learning (Hebbian + auto variance-weighted L2)
            var_prev = self.pi_prev * (1.0 - self.pi_prev)
            self.W += self.eta_W * self.M * (
                np.outer(delta_c, self.pi_prev) - 0.25 * self.W * var_prev[None, :]
            )
            self.b += self.eta_W * delta_c
            var_cur = pi * (1.0 - pi)
            self.Ws += self.eta_Ws * (
                np.outer(delta_s, pi) - (self.Ws * var_cur[None, :]) / self.ss2
            )
            self.bs += self.eta_Ws * delta_s
        # Step 4: Advance time (O(1) temporal memory)
        self.pi_prev = pi
        return {"pi": pi, "x_recon": e_s_bar, "x_pred": self.Ws @ p_hat + self.bs}
\end{verbatim}
}

Empirical sanity check and visual verification (Figure 6). To verify visually that Listing 1 learns and predicts online without backpropagation or history buffers, Figure 6 shows the direct output of running Listing 1 with its default hyperparameters on a standardized 4D phase-shifted sine wave $x_d(t) = \sqrt{2}\,\sin(\omega t + \frac{\pi d}{2})$ ($d=0,1,2,3$, $\omega = 0.8$, $N = 64$, $T = 500$ steps). (a) Convergence occurs rapidly within a few hundred steps, reaching final sensory reconstruction MSE $0.0018$ and one-step-ahead prediction MSE $0.0087$---roughly $70\times$ below the naive persistence baseline $x(t-1)$ ($0.607$); (b) the predicted waveform $\hat{x}_0(t)$ matches the true next step $x_0(t)$ in both phase and amplitude ($r = 0.9997$) rather than lagging like $x_0(t-1)$; and (c) after external input is removed, the recurrent circuit sustains the learned oscillation autonomously across 20 steps.

\begin{figure}[htbp]
\centering
\includegraphics[width=\linewidth]{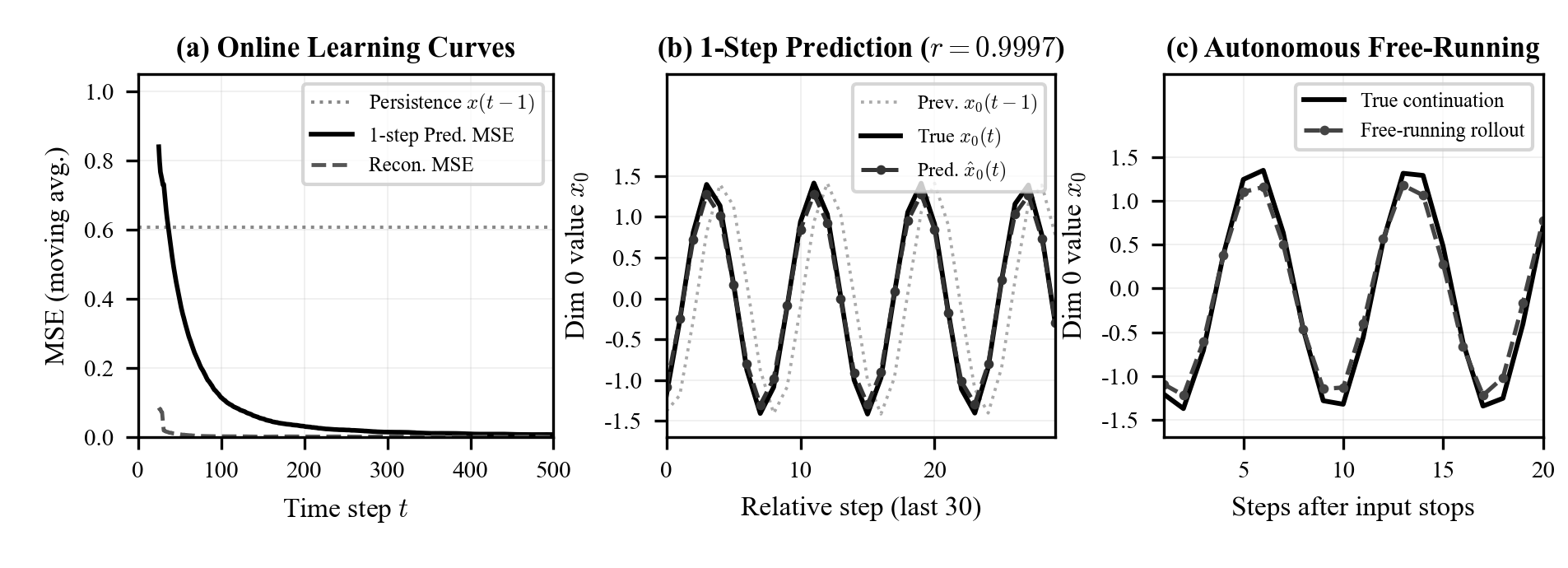}
\caption{Visual verification of online learning, one-step prediction, and autonomous generation using Listing 1 directly with default hyperparameters (4D standardized sine wave, $\omega = 0.8, \; N = 64, \; T = 500$). (a) Moving-average reconstruction MSE (dashed, final $0.0018$) and one-step-ahead prediction MSE (solid, final $0.0087$) compared with the naive persistence baseline $x(t-1)$ (dotted, MSE $= 0.607$). (b) Last 30 steps of Dim 0 showing one-step prediction $\hat{x}_0(t)$ (dashed) matching the true next step $x_0(t)$ (solid, $r = 0.9997$) ahead of the lagging previous value $x_0(t-1)$ (dotted). (c) Autonomous 20-step free-running rollout after external input is removed.}
\end{figure}

\textbf{How to use the trained circuit.} Because the architecture has no task-specific output layer, a trained circuit supports three downstream modes directly by setting \texttt{train=False}:

\begin{itemize}
\item \textbf{One-step-ahead sensory prediction:} Call \texttt{predict\_next()} before observing $x(t)$ to forecast $\hat{x}(t) = W_s \hat{p}(t) + b_s$.
\item \textbf{Autonomous free-running generation:} Feed the circuit's own forecast $\hat{x}(t)$ back as input (or directly iterate $\pi(t) \leftarrow \sigma(W\pi(t-1) + b)$) to sample/roll out future sensory trajectories.
\item \textbf{Unsupervised representation readout:} Use the relaxed firing-probability vector $\pi(t) \in (0, 1)^N$ as a compact, sparse feature vector for simple linear classifiers, clustering, anomaly detection (via surprise $\|\delta_s\|^2$ or $\|\delta_c\|^2$), or downstream control.
\end{itemize}

\subsection{Practical Implementation, Numerical Stability, and Diagnostics Guide}

Table 6 summarizes reference hyperparameter settings and complexity bounds for implementing Algorithm 1 in NumPy or PyTorch.

\begin{table}[htbp]
\centering
\footnotesize
\setlength{\tabcolsep}{4.5pt}
\caption{Practical reference settings and per-step complexity for Algorithm 1.}
\begin{tabularx}{\linewidth}{>{\raggedright\arraybackslash}p{3.4cm}>{\raggedright\arraybackslash}p{3.9cm}>{\raggedright\arraybackslash}X}
\toprule
Component / Hyperparameter & Symbol & Reference Starting Range and Tuning Guideline \\
\midrule
Fast relaxation steps \& rate & $K$, $\eta_e$ & $K = 10\text{--}20$, $\eta_e = 0.1\text{--}0.3$ (cap sensory step $\eta_{e_s}(\sigma_s^{-2}+\sigma_x^{-2}) < 2$) \\
Slow synaptic learning rate & $\eta_W$ & $\eta_W \ll \eta_e$, typically $5 \times 10^{-3}\text{--}3 \times 10^{-2}$ (scale sensory weights by $\eta_{W_s} = \eta_W \sigma_s^2$) \\
Sensory noise variances & $\sigma_x^2$, $\sigma_s^2$ & $\sigma_s^2 \approx 0.02\text{--}0.1, \; \sigma_x^2 \approx 0.01\text{--}0.05$ (matching signal noise level) \\
Per-step compute \& memory & --- & Compute $O(K |E|)$, memory $O(|E| + N)$, temporal history $O(1)$ \\
\bottomrule
\end{tabularx}
\end{table}

\textbf{Minimal two-neuron 1-step hand check.} To verify Algorithm 1 concretely, consider two cortical neurons ($v_1, v_2$) coupled bidirectionally by $W_{12}, W_{21}$, with neuron 1 projecting to a scalar sensory unit $e_s$ ($N_s = 1, W_0 = 1, b_0 = 0$) via $W_{s,11} > 0$. Suppose at $t-1$ neuron 2 fired strongly ($\pi_2^{\mathrm{prev}} \approx 1$) while neuron 1 was quiet ($\pi_1^{\mathrm{prev}} \approx 0$). If an unexpected positive input $x(t) > \bar{e}_s$ arrives at step $t$: (i) Step 2 produces a positive sensory error $\delta_s > 0$, injecting positive feedback $\delta_s W_{s,11} > 0$ into neuron 1 so that its relaxed probability $\pi_1(t)$ rises above its prior prediction $\hat{p}_1(t)$ ($\delta_{c,1} = \pi_1 - \hat{p}_1 > 0$). (ii) Step 3 then increases $W_{12}$ by $\Delta W_{12} = \eta_W[\delta_{c,1}\pi_2^{\mathrm{prev}} - \frac{1}{4}W_{12}\pi_2^{\mathrm{prev}}(1-\pi_2^{\mathrm{prev}})]$, learning the causal temporal transition "neuron 2 fires $\to$ neuron 1 fires next" in a single local update. Because $\pi_2^{\mathrm{prev}} \approx 1$ is confident, its variance-decay factor $\pi_2^{\mathrm{prev}}(1-\pi_2^{\mathrm{prev}}) \approx 0$ leaves the weight virtually unattenuated, whereas weights from uncertain inputs decay automatically.

\textbf{Vectorized matrix implementation (PyTorch / NumPy).} As shown in Listing 1, all steps of Algorithm 1 execute as standard vectorized matrix operations without Python loops over neurons (and support batched sequences directly). With cortical probabilities $\pi \in \mathbb{R}^N$, recurrent weights $W \in \mathbb{R}^{N \times N}$, and sensory weights $W_s \in \mathbb{R}^{N_s \times N}$, Step 2(c) and Step 3(a) take the compact form

\begin{equation}
\begin{aligned}
  e &\leftarrow \mathrm{clip}\!\left(e + \eta_e\Big[-e + \bar{u} + W_s^\top \delta_s - \frac{1 - 2\pi}{2\sigma_s^2} \odot \mathrm{colsum}(W_s^{\odot 2})\Big],\, -15,\, 15\right), \\
  W &\leftarrow W + \eta_W\,M \odot \Big[(\pi - \hat{p})(\pi^{\mathrm{prev}})^\top - \frac{1}{4}\,W \odot \big(\mathbf{1}\,(\pi^{\mathrm{prev}} \odot (1 - \pi^{\mathrm{prev}}))^\top\big)\Big],
  \end{aligned}
\end{equation}

where $\odot$ denotes elementwise multiplication and $\mathrm{colsum}(W_s^{\odot 2})$ is the vector of column-wise squared norms. No autograd graph is ever constructed: inference and learning run entirely as forward tensor operations under \texttt{torch.no\_grad()}.

\begin{itemize}
\item \textbf{Preprocessing and tensor layout:} Standardize each channel or feature dimension of $x(t) \in \mathbb{R}^D$ to zero mean and unit variance so that $\sigma_s^2 = 0.02, \; \sigma_x^2 = 0.01$ works smoothly out of the box. Dense prototypes store $W \in \mathbb{R}^{N \times N}$ with mask $M \in \{0, 1\}^{N \times N}$; large sparse circuits use CSR/COO sparse matrices over active synapses $E$ to achieve $O(K|E|)$ compute and $O(|E|+N)$ memory.
\item \textbf{Numerical stability:} Clip membrane potentials $e_i$ to $[-15, +15]$ to prevent exponential overflow in $\sigma(e_i)$, and call \texttt{reset\_state()} at sequence/episode boundaries so stale $\pi^{\mathrm{prev}}$ does not leak across unrelated episodes.
\item \textbf{Diagnostic checklist:} (a) If $\max_i |\Delta e_i|$ oscillates or diverges during Step 2, halve $\eta_e$. (b) If reconstruction error $\|e_s - \bar{e}_s\|^2$ stalls, decrease $\sigma_s^2$ to weight sensory feedback more strongly or increase the number of relaxation steps $K$. (c) If recurrent weights $W$ grow excessively, verify the sign and presence of the automatic $L_2$ decay term $-\frac{1}{4}W_{ij}\pi_j^{\mathrm{prev}}(1-\pi_j^{\mathrm{prev}})$.
\end{itemize}

\section{Discussion, Limitations, and Future Work}

Through a two-part structure separating general theory (Part I) from minimal instantiation and implementation (Part II), this paper presented a framework for local unsupervised learning on arbitrary recurrent neural circuits. By uniting circuit-wide normalized probability density estimation, causal probability normalization on cyclic graphs ($Z \equiv 1$) via finite transmission delay, and 1-hop local variational free energy decomposition, we showed that fast local inference, prediction-error Hebbian learning, and automatic local $L_2$ weight decay follow directly from a single local variational upper bound---without backpropagation, Softmax, negative-phase sampling, or sequence-length activation buffers.

\textbf{Shift in model design and the role of local probability distributions.} Conventional deep learning has largely pursued higher accuracy by hand-crafting task- and modality-specific parameterizations (such as spatial convolutions, self-attention blocks, and gated recurrent cells). In the proposed framework, rather than prescribing fixed macroscopic layer roles, all neurons follow a shared local density-estimation rule on an arbitrary recurrent graph, allowing internal units to differentiate spontaneously according to connectivity and input statistics and adapt their effective parameterization to the data. Because learning is formulated as minimizing $\mathrm{KL}(P_{\mathrm{true}} \,\|\, p_\theta)$, if the circuit family possesses sufficient representational capacity (universal approximation of the target distribution) and optimization avoids poor local optima, the framework is in principle applicable to arbitrary data distributions regardless of modality. To mitigate degenerate local optima (such as saturated, silent, or redundant units) when scaling up, introducing diversity across per-neuron probability distributions and auxiliary local constraints such as target firing rates are promising directions; accordingly, selecting and combining appropriate local probability distributions $\phi_i$ for individual neurons will be important for scaling and accuracy.

\textbf{Physical parallel hardware implementation and future empirical work.} A further major implication of this architecture is its direct suitability for physically parallel computation. Because every state and synaptic update depends strictly on directly connected 1-hop neighbors---without backward locking, layer-wide Softmax synchronization, or sequence-length external activation buffers---the circuit maps naturally onto decentralized, massively parallel physical substrates where computation and memory are co-located at each synapse, including neuromorphic chips with on-chip learning (Davies et al., 2018), analog/in-memory computing arrays, and event-driven low-power hardware. In follow-up empirical studies, combining practical extensions (such as heterogeneous per-neuron distributions and target firing rates) with systematic evaluations across vision, audio, and language benchmarks---as well as physical parallel hardware implementations---will be key to quantifying the trade-offs in accuracy, throughput, and energy efficiency relative to conventional backpropagation models.

\appendix

\section{Derivation of the Local Quadratic Upper Bound (Eq. 18)}

This appendix summarizes the algebraic steps behind the two relations in Eq. (18): the cortical Bernoulli upper bound and the exact sensory Gaussian variance split.

\textbf{1. Cortical Bernoulli upper bound:} Applying the sigmoid identities $-\ln \sigma(u) = -u + \ln(1 + e^u)$ and $-\ln(1 - \sigma(u)) = \ln(1 + e^u)$ to Eq. (15) yields $-\ln \phi_i(v_i(t) \mid v(t-1), \theta) = -v_i(t)u_i(v) + f(u_i(v))$ with $f(u) := \ln(1 + e^u)$. Because $q(v)$ factorizes across time steps, the bilinear term averages without error ($\mathbb{E}_q[-v_i(t)u_i(v)] = -\pi_i(t)\bar{u}_i$), so subtracting the naive mean-field KL $\mathcal{F}_i^{\mathrm{MF}}$ (Eq. 17) from $\mathcal{F}_i^{\mathrm{exact}}$ cancels both the bilinear and entropy terms:

\begin{equation}
\Delta_i := \mathcal{F}_i^{\mathrm{exact}} - \mathcal{F}_i^{\mathrm{MF}} = \mathbb{E}_q\!\big[f(u_i(v))\big] - f(\bar{u}_i) \;\ge\; 0,
\end{equation}

where $\Delta_i \ge 0$ follows from Jensen's inequality since $f''(u) = \sigma(u)(1 - \sigma(u)) > 0$. Because $f''(u) \le 1/4$ for all $u \in \mathbb{R}$, a second-order Taylor expansion around $\bar{u}_i$ gives

\begin{equation}
f(u_i) \;\le\; f(\bar{u}_i) + f'(\bar{u}_i)(u_i - \bar{u}_i) + \frac{1}{8}(u_i - \bar{u}_i)^2 \qquad (\forall\, u_i \in \mathbb{R}).
\end{equation}

Taking expectations under $q(v)$ eliminates the linear term ($\mathbb{E}_q[u_i - \bar{u}_i] = 0$) and gives $\mathbb{E}_q[(u_i - \bar{u}_i)^2] = \sum_{j=1}^N W_{ij}^2 \pi_j(t-1)(1 - \pi_j(t-1)) =: V_i$ via independence of Bernoulli spikes, yielding $0 \le \Delta_i \le V_i / 8$ (Figure 7).

\textbf{2. Sensory Gaussian variance split:} Setting $Z_r := e_{s,r} - \sum_{j=1}^N W_{s,rj} v_j - b_{s,r}$, we have $\mathbb{E}_q[Z_r] = e_{s,r} - \bar{e}_{s,r}$ and, by independence, $\mathrm{Var}_q(Z_r) = \sum_{j=1}^N W_{s,rj}^2 \pi_j(1 - \pi_j)$. Multiplying $\mathbb{E}_q[Z_r^2] = (\mathbb{E}_q[Z_r])^2 + \mathrm{Var}_q(Z_r)$ by $1/(2\sigma_s^2)$ immediately yields the second line of Eq. (18).

\begin{figure}[htbp]
\centering
\includegraphics[width=\linewidth]{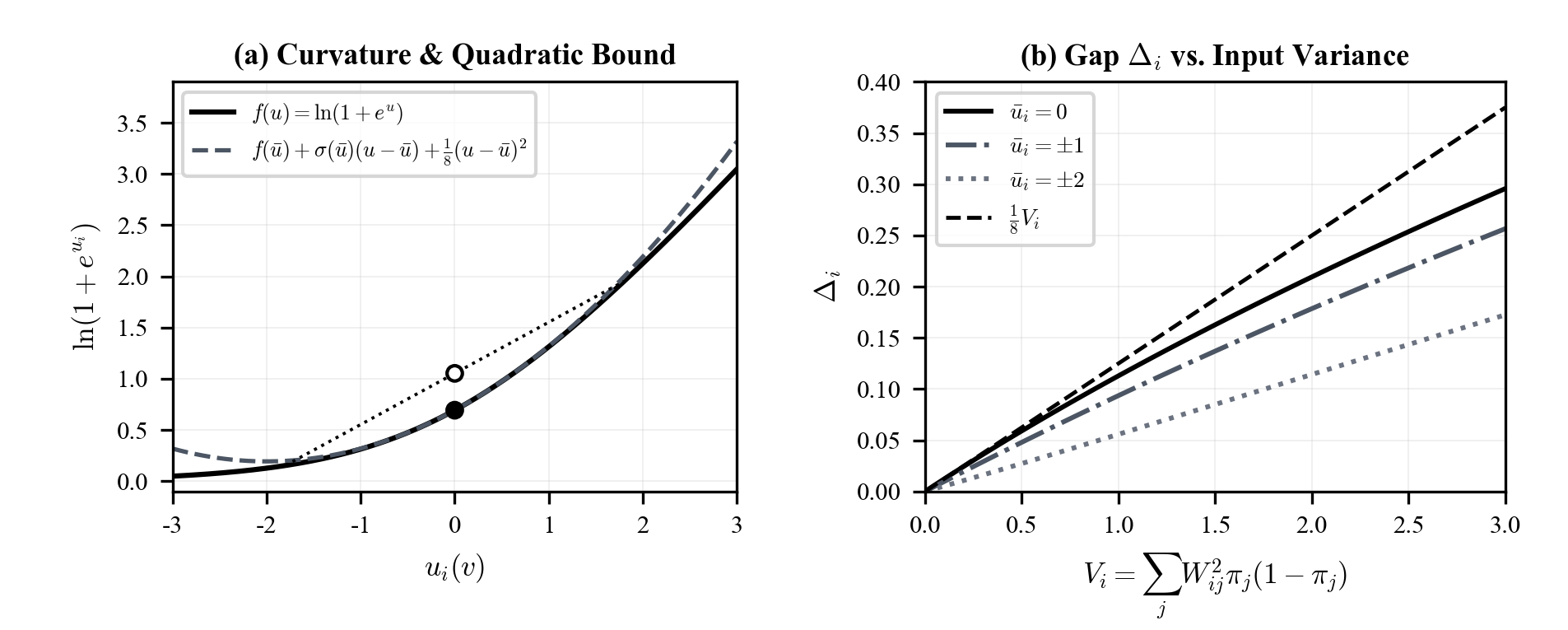}
\caption{Mathematical verification of the local quadratic upper bound (Eqs. 18 and A2). (a) Convexity of softplus $f(u) = \ln(1+e^u)$ and its global quadratic upper bound via $f''(u) \le 1/4$ (Eq. A2). (b) Numerical integration of the mean-field gap $\Delta_i$ versus presynaptic input variance $V_i = \sum_j W_{ij}^2 \pi_j(1-\pi_j)$ compared with the closed-form local bound $V_i / 8$.}
\end{figure}

\section{Notation Reference and Glossary}

Table B1 summarizes all primary symbols used across Part I and Part II (including tensor shapes and time dependence), followed by unified definitions of the core terms used throughout the paper.

\begin{table}[htbp]
\centering
\footnotesize
\setlength{\tabcolsep}{4.5pt}
\caption{Master notation reference for Part I and Part II.}
\begin{tabularx}{\linewidth}{>{\raggedright\arraybackslash}p{3.4cm}>{\raggedright\arraybackslash}p{3.9cm}>{\raggedright\arraybackslash}X}
\toprule
Symbol & Shape / Type & Meaning and Role \\
\midrule
$x(t), \; X = x(1:T)$ & $\mathbb{R}^D$ (step $t$) & Continuous external sensory observation, and sequence of length $T$ \\
$v(t) = (v_1(t), \dots, v_N(t))$ & $\{0, 1\}^N$ (Part II) & Latent state of $N$ internal neurons at step $t$ (binary spikes in Part II) \\
$q(v), \; q_{t,i}$ & Probability dist. & Variational distribution over latent trajectory, and per-neuron factor at step $t$ \\
$\theta$ & All parameters & All slow learnable parameters ($W, b, W_s, b_s, W_0, b_0$ in Part II) \\
$\phi_i, \; \phi_{\mathrm{obs}}$ & Conditional dist. & Single-neuron normalized recurrent transition and observation model \\
$\mathcal{F}(q,\theta), \; \mathcal{F}_t^{\mathrm{upper}}$ & Scalar & Variational free energy ($-\mathrm{ELBO}$), and time-localized step-$t$ quadratic upper bound \\
$e(t) = (e_1(t), \dots, e_N(t))$ & $\mathbb{R}^N$ (step $t$) & Continuous cortical membrane potentials (variational parameters; clipped to $[-15, 15]$) \\
$\pi(t), \; \pi^{\mathrm{prev}}$ & $(0, 1)^N$ & Current firing probabilities $\pi_i(t) = \sigma(e_i(t))$ and previous state $\pi(t-1)$ ($O(1)$ memory) \\
$e_s(t), \; \bar{e}_s(t)$ & $\mathbb{R}^{N_s}$ (step $t$) & Continuous sensory potentials (MAP) and cortical prediction $\bar{e}_s = W_s\pi + b_s$ \\
$\bar{u}(t), \; \hat{p}(t)$ & $\mathbb{R}^N, \; (0,1)^N$ & Mean temporal drive $\bar{u} = W\pi^{\mathrm{prev}} + b$ and predicted probability $\hat{p} = \sigma(\bar{u})$ \\
$\delta_s(t), \; \delta_c(t)$ & $\mathbb{R}^{N_s}, \; \mathbb{R}^N$ & Sensory error $\delta_s = (e_s - \bar{e}_s)/\sigma_s^2$ and cortical prediction error $\delta_c = \pi - \hat{p}$ \\
$W, \; M, \; b$ & $\mathbb{R}^{N \times N}, \{0,1\}^{N \times N}, \mathbb{R}^N$ & Recurrent cortical weight matrix, binary connectivity mask, and cortical bias \\
$W_s, \; b_s$ & $\mathbb{R}^{N_s \times N}, \; \mathbb{R}^{N_s}$ & Cortical-to-sensory generative decoder weights and bias \\
$W_0, \; b_0$ & $\mathbb{R}^{D \times N_s}, \; \mathbb{R}^D$ & Sensory-to-input observation weights and bias (fix $I, 0$ when $N_s = D$) \\
$\tau_q, \tau_\theta$ / $\eta_e, \eta_W$ & Positive scalars & Continuous-time timescales ($\tau_q \ll \tau_\theta$) and discrete step sizes ($\eta_W \ll \eta_e$) \\
\bottomrule
\end{tabularx}
\end{table}

\begin{itemize}
\item \textbf{Causal normalization:} Conditioning each neuron solely on the previous time step ($t-1 \to t$) via finite transmission delay so that unit global normalization $Z(\theta) \equiv 1$ holds automatically on arbitrary cyclic graphs (Section 3.3).
\item \textbf{Variational free energy:} Upper bound $\mathcal{F}(q,\theta) = -\ln p_\theta(X) + \mathrm{KL}(q \,\|\, p_\theta(v \mid X))$ (negative ELBO) whose minimization performs both posterior inference and density learning (Section 4.1).
\item \textbf{Local variational decomposition:} Combining the causal state-space model (Eq. 7) with a factorized mean-field distribution (Eq. 12) so that $\mathcal{F}$ decomposes into a pure 1-hop local sum $\sum_{t,i}\mathcal{F}_{t,i}$ (Section 4.2).
\item \textbf{Timescale separation:} Updating neural states $q$ much faster than synaptic weights $\theta$ ($\tau_q \ll \tau_\theta$) under gradient descent on the same local objective $\mathcal{F}(q,\theta)$, unifying fast inference and slow learning (Section 4.3).
\item \textbf{Offline smoothing:} Jointly optimizing the full-trajectory sum $\sum_t \mathcal{F}_t^{\mathrm{upper}}$ over $q_1, \dots, q_T$ using both past ($t-1$) and future ($t+1$) information (Section 6.3).
\item \textbf{Online causal filtering:} Real-time approximation holding past $q_{t-1}$ fixed and sequentially minimizing the time-localized step-$t$ predictive free energy $\mathcal{F}_t^{\mathrm{upper}}$ with $O(1)$ temporal memory (Eqs. 19, 23--26, Algorithm 1; Sections 5.3, 6.3, and 7.2).
\end{itemize}

\section*{References}

\begin{enumerate}
\small
\item Ackley, D. H., Hinton, G. E., \& Sejnowski, T. J. (1985). A learning algorithm for Boltzmann machines. \emph{Cognitive Science}, 9(1), 147--169.
\item Bellec, G., Scherr, F., Subramoney, A., Hajek, E., Salaj, D., Legenstein, R., \& Maass, W. (2020). A solution to the learning dilemma for recurrent networks of spiking neurons. \emph{Nature Communications}, 11, 3625.
\item Crick, F. (1989). The recent excitement about neural networks. \emph{Nature}, 337(6203), 129--132.
\item Davies, M., Srinivasa, N., Lin, T.-H., Chinya, G., Cao, Y., Choday, S. H., et al. (2018). Loihi: A neuromorphic manycore processor with on-chip learning. \emph{IEEE Micro}, 38(1), 82--99.
\item Friston, K. (2010). The free-energy principle: a unified brain theory? \emph{Nature Reviews Neuroscience}, 11(2), 127--138.
\item Hebb, D. O. (1949). \emph{The Organization of Behavior: A Neuropsychological Theory}. Wiley, New York.
\item Hinton, G. E. (2002). Training products of experts by minimizing contrastive divergence. \emph{Neural Computation}, 14(8), 1771--1800.
\item Hinton, G. (2022). The Forward-Forward algorithm: Some preliminary investigations. \emph{arXiv preprint arXiv:2212.13345}.
\item Hinton, G. E., Dayan, P., Frey, B. J., \& Neal, R. M. (1995). The "wake-sleep" algorithm for unsupervised neural networks. \emph{Science}, 268(5214), 1158--1161.
\item Jaakkola, T. S., \& Jordan, M. I. (1997). A variational approach to Bayesian logistic regression models and their extensions. In \emph{Proceedings of the Sixth International Workshop on Artificial Intelligence and Statistics (AISTATS)}, pp. 283--294.
\item Katayose, T. (2023). Learning principle and mathematical realization of the learning mechanism in the brain. \emph{arXiv preprint arXiv:2311.13341v1}.
\item Kingma, D. P., \& Welling, M. (2014). Auto-encoding variational Bayes. In \emph{Proceedings of ICLR}.
\item Lillicrap, T. P., Santoro, A., Marris, L., Akerman, C. J., \& Hinton, G. (2020). Backpropagation and the brain. \emph{Nature Reviews Neuroscience}, 21(6), 335--346.
\item Millidge, B., Seth, A. K., \& Buckley, C. L. (2021). Predictive coding: a theoretical and experimental review. \emph{arXiv preprint arXiv:2107.12979}.
\item Neal, R. M. (1992). Connectionist learning of belief networks. \emph{Artificial Intelligence}, 56(1), 71--113.
\item Neal, R. M., \& Hinton, G. E. (1998). A view of the EM algorithm that justifies incremental, sparse, and other variants. In M. I. Jordan (Ed.), \emph{Learning in Graphical Models}, pp. 355--368. Kluwer Academic Publishers.
\item Rao, R. P. N., \& Ballard, D. H. (1999). Predictive coding in the visual cortex. \emph{Nature Neuroscience}, 2(1), 79--87.
\item Rumelhart, D. E., Hinton, G. E., \& Williams, R. J. (1986). Learning representations by back-propagating errors. \emph{Nature}, 323(6088), 533--536.
\item Scellier, B., \& Bengio, Y. (2017). Equilibrium propagation: Bridging the gap between energy-based models and backpropagation. \emph{Frontiers in Computational Neuroscience}, 11, 24.
\item Vaswani, A., Shazeer, N., Parmar, N., Uszkoreit, J., Jones, L., Gomez, A. N., Kaiser, \L{}., \& Polosukhin, I. (2017). Attention is all you need. In \emph{Advances in Neural Information Processing Systems (NeurIPS)}, 30.
\item Whittington, J. C. R., \& Bogacz, R. (2017). An approximation of the error backpropagation algorithm in a predictive coding network with local Hebbian synaptic plasticity. \emph{Neural Computation}, 29(5), 1229--1262.
\item Williams, R. J., \& Zipser, D. (1989). A learning algorithm for continually running fully recurrent neural networks. \emph{Neural Computation}, 1(2), 270--280.
\end{enumerate}

\end{document}